\def\SSUREAfterPaper{%
\FloatBarrier
\clearpage
\appendix
\def\SSUREAppendixIncluded{1}%
\ifdefined\SSUREAppendixIncluded
\def\SSUREAppendixFooter{}
\else
\pdfminorversion=5
\documentclass[letterpaper]{article} 
\usepackage{aaai2027}  
\usepackage[hyphens]{url}  
\usepackage{graphicx} 
\urlstyle{rm} 
\def\UrlFont{\rm}  
\usepackage{natbib}  
\usepackage{caption} 
\frenchspacing  

\usepackage{booktabs}
\usepackage{amsmath}
\usepackage{amssymb}
\usepackage{multirow}
\usepackage{subfig}
\newcommand{\rv}[1]{\textcolor{black}{#1}}

\pdfinfo{
/TemplateVersion (2027.1)
}

\setcounter{secnumdepth}{2} 

\title{\rv{Supplementary Material for S-SURE: Recovering Multiple Forgotten Samples from Noisy Machine Unlearning}}
\author{
Hoang-Trung Le-Pham\textsuperscript{\rm 1,2},
Kim-Hung Le\textsuperscript{\rm 1,2}\corresponding
}
\affiliations{
\textsuperscript{\rm 1}University of Information Technology, Ho Chi Minh City, Vietnam\\
\textsuperscript{\rm 2}Vietnam National University, Ho Chi Minh City, Viet Nam
}

\begin{document}

\maketitle
\def\SSUREAppendixFooter{\bibliography{aaai2027}\end{document}}
\fi

\makeatletter
\setlength{\@fptop}{0pt}
\setlength{\@fpsep}{8pt plus 1pt minus 1pt}
\setlength{\@fpbot}{0pt plus 1fil}
\setlength{\@dblfptop}{0pt}
\setlength{\@dblfpsep}{8pt plus 1pt minus 1pt}
\setlength{\@dblfpbot}{0pt plus 1fil}
\makeatother
\renewcommand{\topfraction}{0.95}
\renewcommand{\bottomfraction}{0.90}
\renewcommand{\textfraction}{0.05}
\renewcommand{\floatpagefraction}{0.80}
\renewcommand{\dbltopfraction}{0.95}
\renewcommand{\dblfloatpagefraction}{0.80}
\setcounter{topnumber}{5}
\setcounter{bottomnumber}{3}
\setcounter{totalnumber}{8}
\setcounter{dbltopnumber}{3}
\raggedbottom

\section{Additional methodological details}
\rv{This section expands the regime-specific observation model and ICA objective used in the main paper. We first derive the noisy linear mixture in each leakage regime and then state the complete separation objective.}

\subsection{Regime-specific linear-mixture derivations}
For the evaluated GDA procedure, let $g_t=\nabla\mathcal{L}_{\mathrm{retain}}(\theta_t)-\nabla\mathcal{L}_{\mathrm{forget}}(\theta_t)$ and $c_t=\min\{1,1/\lVert g_t\rVert_2\}$. We use global gradient-norm clipping at $1.0$, so $\theta_{t+1}=\theta_t-\eta_t c_t g_t$, and the observed checkpoint signal is $\nabla^*=\theta_0-\theta_T$. Let $x_j=x_j^{(0)}$ denote the original-model embedding. Grouping the forget contribution across the $T$ steps gives
\begin{align}
\nabla^*_{w_i}
&=\sum_{j=1}^{n}\widetilde{A}_{ij}x_j^T
+N_i^{\mathrm{drift}}+R_i, \nonumber\\
\widetilde{A}_{ij}
&=-\sum_{t=0}^{T-1}\eta_t c_t\delta_{ij}^{(t)}.
\end{align}
Here, $N_i^{\mathrm{drift}}=-\sum_{j=1}^{n}\sum_{t=0}^{T-1}\eta_t c_t\delta_{ij}^{(t)}(x_j^{(t)}-x_j)^T$ captures activation drift, while $R_i$ collects the clipped retain-set contribution and stochastic effects. Both terms are absorbed into the residual matrix $N$.

\rv{The exact-oracle regime yields the same mixture form through a different observation channel.} Let $A_\theta,X_\theta$ and $A_u,X_u$ denote the mixing coefficients and features at the original and retrained models, respectively. Taking $X=X_u$ yields
\begin{align}
G_{\mathrm{oracle}}
&=A_\theta X_\theta-A_uX_u \nonumber\\
&=(A_\theta-A_u)X_u+A_\theta(X_\theta-X_u) \nonumber\\
&=\widetilde{A}X+N^{\mathrm{drift}},
\end{align}
where $\widetilde{A}=A_\theta-A_u$ and $N^{\mathrm{drift}}=A_\theta(X_\theta-X_u)$. Thus, the recovered source matrix lies in the retrained model's representation space. Together, the two derivations motivate $G\approx\widetilde{A}X+N$.

\subsection{Detailed ICA objective}
\rv{Having established the common noisy-mixture form, we next specify the separation objective.} Given the observed matrix $G$, we center and whiten it while retaining $n$ components:
\begin{align}
G_c &= G-\mu_G\mathbf{1}^{T}, &
G_w &= W_{\mathrm{white}}G_c,
\end{align}
where $\mu_G\in\mathbb{R}^{m\times 1}$ contains the row means. ICA learns a unit-row unmixing matrix $W_{\mathrm{ICA}}$ from $G_w$, giving $\hat X_c=W_{\mathrm{ICA}}G_w$. Restoring the removed mean gives
\begin{align}
\hat X
&=\hat X_c+W_{\mathrm{ICA}}W_{\mathrm{white}}\mu_G\mathbf{1}^{T}
=W_{\mathrm{eff}}G, \\
W_{\mathrm{eff}}&=W_{\mathrm{ICA}}W_{\mathrm{white}}
\in\mathbb{R}^{n\times m}.
\end{align}

For centered separated component $\hat{x}_{c,j}\in\mathbb{R}^{d_\ell}$, the log-cosh contrast surrogate averages over its feature coordinates:
\begin{align}
J(\hat{x}_{c,j})=\left[\frac{1}{d_\ell}\sum_{k=1}^{d_\ell}\frac{1}{a}\log\cosh(a\hat{x}_{c,jk})\right]^2,
\end{align}
where $a=1$ in all reported experiments. For numerical stability, the implementation clips $a\hat{x}_{c,jk}$ to $[-10,10]$ before evaluating $\log\cosh$. We optimize $W_{\mathrm{ICA}}\in\mathbb{R}^{n\times n}$ under $\|w_i\|_2=1$ for every row. The decorrelation penalty is
\begin{align}
\mathcal{R}_{\mathrm{decor}}
=\operatorname{mean}\!\left[
\exp\!\left(\tau\left|W_{\mathrm{ICA}}W_{\mathrm{ICA}}^T\right|\right)-1
\right].
\end{align}
Here, $\tau>0$ is the decorrelation temperature. The mean is taken over the full pairwise cosine matrix $|W_{\mathrm{ICA}}W_{\mathrm{ICA}}^T|$. Its diagonal entries contribute an optimization-independent constant because every row has unit norm. This penalty discourages redundant directions but does not guarantee mutual independence. When separation is performed directly in image space for FC, we use the total-variation prior
\begin{align}
\mathcal R_P(\hat X)
&=\operatorname{mean}_{j,c,h,w}\!\left|\hat X_{j,c,h,w+1}-\hat X_{j,c,h,w}\right| \nonumber\\
&\quad+\operatorname{mean}_{j,c,h,w}\!\left|\hat X_{j,c,h+1,w}-\hat X_{j,c,h,w}\right|.
\end{align}
Here, each recovered row is reshaped to the image dimensions before evaluating the penalty. In the implementation, \(\lambda_{P,\mathrm{ICA}}\) corresponds to the CLI argument \texttt{--tv}. All reported input-space experiments use \texttt{--tv=0.1}. The implementation also exposes optional negative-value and elementwise \(\ell_1\) penalties through \texttt{--nv} and \texttt{--l1}, respectively, but both are set to zero in the reported experiments and are not part of \(\mathcal R_P\) evaluated here. For feature-space separation, \(\mathcal R_P=0\) in the reported experiments. Let $W_{\mathrm{eff}}=W_{\mathrm{ICA}}W_{\mathrm{white}}$. The resulting loss is
\begin{align}
\mathcal L_{\mathrm{total}}
&=-\mathbb E_j[J(\hat{x}_{c,j})]
+\lambda_{\mathrm{decor}}\mathcal R_{\mathrm{decor}}
+\lambda_{P,\mathrm{ICA}}\mathcal R_P \nonumber\\
&\quad+\lambda_F\|W_{\mathrm{eff}}\|_F^2.
\end{align}
After each Adam update $\Delta_t$, we set $W_{\mathrm{ICA}}^{(t+1)}=\operatorname{RowNorm}(W_{\mathrm{ICA}}^{(t)}+\Delta_t)$. For every residual matrix $N$,
\begin{align}
\|W_{\mathrm{eff}}N\|_F\leq\|W_{\mathrm{eff}}\|_F\|N\|_2.
\end{align}
If $W_{\mathrm{eff}}$ is fixed independently of a zero-mean perturbation whose $d_\ell$ columns have common covariance $\Sigma_N$, then
\begin{align}
\mathbb E\|W_{\mathrm{eff}}N\|_F^2
&=d_\ell\operatorname{tr}(W_{\mathrm{eff}}\Sigma_NW_{\mathrm{eff}}^T) \nonumber\\
&\leq d_\ell\|\Sigma_N\|_2\|W_{\mathrm{eff}}\|_F^2.
\end{align}
The first inequality is deterministic and applies to the observed residual. The expectation statement requires the stated independence condition. In the signal-preserving regime considered in the main paper, the ICA contrast fixes the separation and a small $\lambda_F$ makes the Frobenius term a minimum-norm tie-breaker among signal-preserving operators. It therefore lowers the residual-amplification ceiling without attenuating the recovered signal. \rv{Section~\ref{sec:supp-frobenius-statistics} evaluates this role empirically rather than assuming that the penalty improves every setting uniformly.}

\section{Reproducibility details}
\rv{This section records the model, unlearning, attack, and evaluation settings used throughout the experiments.}

\subsection{Models, data, and unlearning}\label{sec:supp-models-data-unlearning}
The original FC, ConvNet, and ResNet18 models are trained for $50$ epochs with Adam, learning rate $10^{-3}$, and batch size $128$. FC has a $d_{\ell}\!\rightarrow\!256\!\rightarrow\!C$ classifier. ConvNet applies one $64$-channel convolution and max pooling before a $16{,}384\!\rightarrow\!256\!\rightarrow\!128\!\rightarrow\!C$ classifier on CIFAR10/CIFAR100. The corresponding first-linear input dimension is $147{,}456$ on STL10. ResNet18 replaces average pooling by flattening and uses a $d_{\ell}\!\rightarrow\!512\!\rightarrow\!C$ head, where $d_{\ell}=8192$ on CIFAR10/CIFAR100 and $d_{\ell}=4608$ on STL10. The attacked layers are the first linear layers of these heads, with output widths $256$, $256$, and $512$, respectively.

\rv{The additional experiments extend the evaluation to LFW \cite{article} using FC, ConvNet, ResNet18, and an ImageNet-pretrained ViT-B/16 \cite{deng2009imagenet,dosovitskiy2020image}. LFW uses a deterministic $80/20$ within-identity split with seed $42$. Images are resized to $96\times96$, augmented with random resized crops and horizontal flips during training, and normalized using the ImageNet mean and standard deviation.}

\rv{For ViT-B/16, the evaluation covers CIFAR10, CIFAR100, STL10, and LFW. The backbone bilinearly resizes inputs to $224\times224$, and the CLS-token MLP head has dimensions $768\!\rightarrow\!256\!\rightarrow\!C$ with a Tanh activation. We attack its 256-unit hidden fully connected layer. The pretrained backbone and MLP head are jointly trained with AdamW, learning rate $10^{-4}$, weight decay $0.05$, batch size $32$, and a cosine schedule for at most $30$ epochs with early stopping. ViT-B/16 uses $20{,}000$ ICA iterations with learning rate $0.01$, $\lambda_{\rm decor}=5$, and $\tau=7.5$, followed by feature inversion with learning rate $0.1$. These experiments evaluate both leakage regimes with $n\in\{8,16,32\}$.}

\rv{Approximate unlearning applies $20$ equal-weight gradient descent--ascent steps with learning rate $0.01$. Ascent uses the forget loss, descent uses the retain loss, and the combined full-model direction is globally clipped to norm $1.0$ at every step. By contrast, Exact+O independently retrains FC, ConvNet, and ResNet18 on the retained set for $50$ epochs with Adam, learning rate $10^{-3}$, and batch size $128$. For ViT-B/16, Exact+O instead uses the AdamW training protocol with early stopping described above. At the attacked layer $\ell^*$, the trusted service internally evaluates the aggregate forget-set gradient at the two fixed checkpoints and releases only their precomputed difference. It releases neither constituent gradient nor any per-sample gradient.}

\rv{The deletion sizes are $n\in\{1,8,16,32\}$ where used by the corresponding experiment. The $n=1$ setting provides a no-separation reference, whereas $n=8$--$32$ measures the effect of batch aggregation targeted by S-SURE. We stop at $n=32$ because PSNR decreases from $n=8$ to $n=32$ in all 18 baseline-comparison settings, while residual unlearning noise further limits separation at larger batch sizes.}

\paragraph{HRec adaptation.}
HRec was originally evaluated on comparatively simple predictive models. For the cross-setting reference in the main paper, we extend its reconstruction procedure to FC, ConvNet, and ResNet18 and restrict it to the same architecture-specific attacked layer. \rv{Accordingly,} in each leakage regime, adapted HRec receives the same attacked-layer signal used by S-SURE: the attacked-layer checkpoint delta under approximate unlearning and the precomputed aggregate gradient difference under Exact+O. No Fisher estimate or auxiliary retain samples are used. Dummy inputs are optimized against this signal using normalized $\ell_2$ gradient matching plus a $0.1$-weighted cosine loss and total variation. FC uses $5{,}000$ Adam iterations, learning rate $0.1$, and TV weight $10^{-4}$. ConvNet uses $10{,}000$ iterations, learning rate $0.01$, and TV weight $10^{-3}$. ResNet18 uses $12{,}000$ iterations with the ConvNet learning rate and TV weight. \rv{All methods compared within a setting use the same forget/retain split and deletion batches.}

\subsection{\rv{Feature-inversion objective}}
\rv{After signal separation, the treatment of the source estimate $\hat{X}$ depends on the attacked layer. Input-space rows require no further inversion, whereas hidden embeddings must be mapped back to images.} Feature inversion uses the regime-specific reference model
\begin{align}
\vartheta_r =
\begin{cases}
\theta, & \text{approximate},\\
\theta_u, & \text{exact oracle}.
\end{cases}
\end{align}
When the selected layer receives nonnegative post-activation features, we resolve the ICA sign ambiguity before feature inversion by defining $\hat{X}^{+}=|\hat{X}|$ elementwise. Positive scale ambiguity is immaterial to the cosine-similarity term. The permutation remains arbitrary because S-SURE reconstructs an unordered set.

We employ a Feature Inversion Attack (FIA) \cite{Mahendran_2015_CVPR}. Let $X^*=\{x_1^*,\ldots,x_n^*\}$ denote the dummy input batch and let $Y^*$ denote learnable dummy labels. We jointly optimize $X^*$ and $Y^*$ using the recovered features $\hat{X}^{+}$ and the regime-specific observed signal $\nabla^*_{\ell^*}$ by minimizing
\begin{align}
\mathcal{L}_{\mathrm{rec}}
&=\frac{\lambda_{\mathrm{FI}}}{n}\sum_{j=1}^{n}
\left[1-\operatorname{CS}\!\left(
\operatorname{Enc}_{\vartheta_r}(x_j^*),\hat{x}^{+}_j
\right)\right] \nonumber\\
&\quad+\lambda_{\mathrm{GM}}
\mathcal{D}_{\mathrm{grad}}\!\left(\right. \nonumber\\
&\qquad\left.g_{\ell^*}(\vartheta_r;X^*,Y^*),
\nabla^*_{\ell^*}\right)
+\lambda_{\mathrm{TV}}\operatorname{TV}(X^*).
\end{align}
Here, $\operatorname{Enc}_{\vartheta_r}(\cdot)$ denotes the layers preceding the target fully connected layer. The operator $\operatorname{CS}$ is cosine similarity, \rv{$\mathcal{D}_{\mathrm{grad}}$ is an auxiliary feature-inversion heuristic that measures the cosine distance between the dummy batch gradient and the regime-specific attacked-layer signal}, and $\operatorname{TV}$ denotes total variation. Optimization begins from randomly initialized dummy inputs, which are projected onto the valid normalized pixel range after each step. The labels are optimized jointly with the inputs, and the attacker receives no forgotten labels.

\subsection{Attack optimization}
\rv{The following canonical presets instantiate the objectives above in the main reconstruction experiments.} For FC, Approx. uses ICA learning rate $0.001$, $\lambda_{\rm decor}=3$, $\tau=5.5$, and $40{,}000$ ICA iterations. Exact+O uses learning rate $0.01$ with the same remaining settings. FC separation directly returns image-space sources and therefore requires no feature-inversion stage. For ConvNet, Approx. uses ICA learning rate $0.01$, $\lambda_{\rm decor}=3$, $\tau=5.5$, $20{,}000$ ICA iterations, and $25{,}000$ feature-inversion iterations. Exact+O uses $\lambda_{\rm decor}=5$, $\tau=7.5$, $40{,}000$ ICA iterations, and $50{,}000$ feature-inversion iterations. ResNet18 uses ICA learning rate $0.01$, $\lambda_{\rm decor}=5$, and $\tau=7.5$ in both regimes, with $20{,}000$ ICA and $25{,}000$ feature-inversion iterations.

ICA initializes $W_{\mathrm{ICA}}$ to the identity, uses Adam, clips its gradient norm to $1.0$, and projects every row to unit norm after each update. Whitening retains $n$ components, adds $10^{-6}I$ to the covariance matrix, and uses an eigenvalue square-root epsilon of $10^{-8}$. Common weights are $\lambda_F=0.01$ and unit weight on the log-cosh contrast. Input-space FC experiments use $\lambda_{P,\mathrm{ICA}}=0.1$ through \texttt{--tv=0.1}. Feature-space experiments set this ICA prior to zero. Feature inversion uses Adam with learning rate $0.1$, cosine scheduling, $\lambda_{\mathrm{FI}}=0.8$, $\lambda_{\mathrm{GM}}=1$, and $\lambda_{\mathrm{TV}}=0.1$. Its gradient-matching term compares the dummy attacked-layer gradient with the regime-specific attacked-layer signal. Dummy inputs are projected to the valid normalized pixel range after every update, and dummy labels are jointly optimized.

\rv{By contrast, the deletion-count misspecification diagnostic uses $1{,}000$ ICA iterations. This reduced budget is used only for the diagnostic and not for the main reconstruction table.}

\subsection{\rv{Deletion-request protocols}}
\rv{The non-IID and class-imbalanced experiments preserve the batch size used in the main evaluation while changing the composition of the deletion stream. For the class-imbalanced setting, the $10{:}1$ ratio is defined over the complete 80-sample stream. The class-level proxy uses one fixed class across ten batches of eight samples because deleting the entire class in one batch would violate $m\geq n$.}

\subsection{\rv{Rank-based deletion-count estimation}}\label{sec:supp-count-estimation}
\rv{When $n$ is unavailable from request metadata or audit logs, we diagnostically apply SVD to the centered observation $G_c$, count the components $r_{\mathrm{MP}}$ above a Marchenko--Pastur noise threshold \cite{marvcenko1967distribution}, and use the regime-specific proxy $\hat n=\lceil r_{\mathrm{MP}}/2\rceil$. Structured residuals can add or suppress spectral directions and bias the estimate, so the main experiments retain the metadata assumption.}

\subsection{\rv{Runtime comparison}}
\rv{Beyond attack quality, Table~\ref{tab:runtime-comparison} compares the wall-clock cost of unlearning and subsequent S-SURE recovery for the same CIFAR10 deletion batch with $n=32$ on an NVIDIA GeForce RTX 4080 SUPER. Approx. reports GDA unlearning followed by recovery from the checkpoint update, whereas Exact+O reports retained-data retraining followed by recovery from the aggregate-gradient oracle.}

\begin{table}[!htbp]
\centering
\caption{\rv{Wall-clock time in seconds, reported as mean $\pm$ standard deviation over five runs.}}
\label{tab:runtime-comparison}
\small
\setlength{\tabcolsep}{3pt}
\begin{tabular}{@{}llrr@{}}
\toprule
\rv{Model} & \rv{Operation} & \rv{Approx.} & \rv{Exact+O} \\
\midrule
\multirow{2}{*}{\rv{FC}}
 & \rv{Base operation} & \rv{$0.029\pm0.015$} & \rv{$225.61\pm2.00$} \\
 & \rv{S-SURE recovery} & \rv{$33.29\pm0.25$} & \rv{$33.43\pm0.62$} \\
\multirow{2}{*}{\rv{ConvNet}}
 & \rv{Base operation} & \rv{$0.030\pm0.003$} & \rv{$230.31\pm2.73$} \\
 & \rv{S-SURE recovery} & \rv{$69.06\pm0.36$} & \rv{$138.17\pm0.98$} \\
\multirow{2}{*}{\rv{ResNet18}}
 & \rv{Base operation} & \rv{$0.237\pm0.004$} & \rv{$380.46\pm0.72$} \\
 & \rv{S-SURE recovery} & \rv{$234.14\pm0.38$} & \rv{$233.95\pm0.12$} \\
\bottomrule
\end{tabular}
\end{table}

\subsection{\rv{Evaluation and matching protocol}}
\rv{Finally, we distinguish attack-side processing from evaluator-only alignment.} ICA returns an unordered set and is ambiguous up to sign and scale. For feature-space evaluation, recovered and true centered components are matched one-to-one by the Hungarian algorithm using absolute cosine similarity. After matching, a least-squares scalar and offset are fitted only for NMSE and $R^2$ evaluation. \rv{For direct FC image-space separation, recovered sources are min--max scaled to $[0,1]$ without ground truth, which is used only to select ICA polarity and perform Hungarian matching at evaluation under the same protocol for all baselines.}

For feature inversion, carrying an evaluator permutation into the dummy-input indices only relabels an unordered optimization problem: the feature loss is summed over components, and the gradient-matching term is invariant to a common permutation of the dummy batch. It therefore does not associate an output with a deletion record or improve the unordered reconstruction objective. MSE, PSNR, and LPIPS are computed after this evaluation alignment. Reported means and standard deviations aggregate sample-level metrics over the ten deletion batches in each setting.

\section{Additional experimental results}
\rv{This section expands the aggregate results in the main paper. We first report per-dataset reconstruction metrics, then examine regularization and robustness, and finally provide complete leakage metrics and qualitative examples.}

\subsection{Detailed reconstruction metrics}
\rv{Tables~\ref{tab:detailed-mse} and~\ref{tab:detailed-lpips} expand the aggregate S-SURE reconstruction results into per-dataset MSE and LPIPS statistics for each architecture, regime, and deletion-batch size. Tables~\ref{tab:detailed-hu-lpips} and~\ref{tab:detailed-hrec-lpips} report the corresponding per-dataset LPIPS values for Hu-UIA and HRec. C10 and C100 denote CIFAR10 and CIFAR100, respectively.}

\rv{Table~\ref{tab:detailed-mse} shows that FC and ConvNet have MSE below $0.1$ in every listed setting. Under approximate unlearning at $n=8$, STL10--FC reaches $0.014\pm0.012$ MSE. Table~\ref{tab:detailed-lpips} further shows that CIFAR10--FC reaches $0.026\pm0.024$ LPIPS in the same regime and batch size. ResNet18 has higher MSE in several settings, including values near $0.12$ at $n=32$.}

\rv{Taken together with the main-paper PSNR results, the LPIPS values in Table~\ref{tab:detailed-lpips} show that the two metrics do not rank the leakage regimes consistently for ResNet18. For example, approximate unlearning has higher PSNR than Exact+O on CIFAR10 at batch size $8$ ($10.79$ versus $9.91$ dB) but also higher LPIPS ($0.574$ versus $0.202$). We therefore report both pixel-level and perceptual metrics rather than treating either regime as uniformly easier.}

\begin{center}
\centering
\small
\setlength{\tabcolsep}{1pt}
\begin{tabular}{@{}llrccc@{}}
\toprule
Data & Regime & $n$ & FC & ConvNet & ResNet18 \\
\midrule
\multirow{6}{*}{C10} & \multirow{3}{*}{Exact+O} & 8  & $0.025\pm0.021$ & $0.046\pm0.018$ & $0.110\pm0.046$ \\
 & & 16 & $0.028\pm0.017$ & $0.079\pm0.048$ & $0.112\pm0.039$ \\
 & & 32 & $0.044\pm0.025$ & $0.091\pm0.033$ & $0.127\pm0.050$ \\
 & \multirow{3}{*}{Approx.} & 8  & $0.024\pm0.032$ & $0.062\pm0.031$ & $0.091\pm0.036$ \\
 & & 16 & $0.028\pm0.027$ & $0.081\pm0.029$ & $0.086\pm0.038$ \\
 & & 32 & $0.040\pm0.020$ & $0.085\pm0.031$ & $0.125\pm0.044$ \\
\midrule
\multirow{6}{*}{STL10} & \multirow{3}{*}{Exact+O} & 8  & $0.022\pm0.034$ & $0.074\pm0.031$ & $0.099\pm0.038$ \\
 & & 16 & $0.023\pm0.022$ & $0.079\pm0.031$ & $0.099\pm0.032$ \\
 & & 32 & $0.024\pm0.015$ & $0.078\pm0.028$ & $0.111\pm0.037$ \\
 & \multirow{3}{*}{Approx.} & 8  & $0.014\pm0.012$ & $0.056\pm0.018$ & $0.075\pm0.033$ \\
 & & 16 & $0.019\pm0.015$ & $0.061\pm0.026$ & $0.087\pm0.021$ \\
 & & 32 & $0.024\pm0.013$ & $0.074\pm0.024$ & $0.099\pm0.039$ \\
\midrule
\multirow{6}{*}{C100} & \multirow{3}{*}{Exact+O} & 8  & $0.067\pm0.043$ & $0.078\pm0.049$ & $0.100\pm0.049$ \\
 & & 16 & $0.087\pm0.041$ & $0.089\pm0.032$ & $0.116\pm0.042$ \\
 & & 32 & $0.091\pm0.035$ & $0.093\pm0.031$ & $0.129\pm0.080$ \\
 & \multirow{3}{*}{Approx.} & 8  & $0.042\pm0.021$ & $0.079\pm0.048$ & $0.099\pm0.054$ \\
 & & 16 & $0.064\pm0.044$ & $0.094\pm0.051$ & $0.102\pm0.049$ \\
 & & 32 & $0.068\pm0.038$ & $0.097\pm0.048$ & $0.108\pm0.043$ \\
\bottomrule
\end{tabular}
\captionof{table}{\rv{S-SURE MSE, reported as mean $\pm$ standard deviation over ten deletion batches.}}
\label{tab:detailed-mse}
\end{center}

\begin{center}
\centering
\small
\setlength{\tabcolsep}{1pt}
\begin{tabular}{@{}llrccc@{}}
\toprule
Data & Regime & $n$ & FC & ConvNet & ResNet18 \\
\midrule
\multirow{6}{*}{C10} & \multirow{3}{*}{Exact+O} & 8  & $0.033\pm0.029$ & $0.072\pm0.054$ & $0.202\pm0.071$ \\
 & & 16 & $0.041\pm0.025$ & $0.204\pm0.106$ & $0.267\pm0.066$ \\
 & & 32 & $0.077\pm0.052$ & $0.215\pm0.058$ & $0.216\pm0.055$ \\
 & \multirow{3}{*}{Approx.} & 8  & $0.026\pm0.024$ & $0.073\pm0.036$ & $0.574\pm0.103$ \\
 & & 16 & $0.035\pm0.028$ & $0.193\pm0.077$ & $0.514\pm0.089$ \\
 & & 32 & $0.065\pm0.027$ & $0.201\pm0.047$ & $0.231\pm0.072$ \\
\midrule
\multirow{6}{*}{STL10} & \multirow{3}{*}{Exact+O} & 8  & $0.146\pm0.230$ & $0.597\pm0.087$ & $0.606\pm0.061$ \\
 & & 16 & $0.111\pm0.068$ & $0.642\pm0.111$ & $0.581\pm0.072$ \\
 & & 32 & $0.124\pm0.062$ & $0.677\pm0.080$ & $0.577\pm0.060$ \\
 & \multirow{3}{*}{Approx.} & 8  & $0.100\pm0.080$ & $0.596\pm0.192$ & $0.538\pm0.080$ \\
 & & 16 & $0.093\pm0.064$ & $0.521\pm0.087$ & $0.580\pm0.063$ \\
 & & 32 & $0.121\pm0.050$ & $0.690\pm0.075$ & $0.582\pm0.062$ \\
\midrule
\multirow{6}{*}{C100} & \multirow{3}{*}{Exact+O} & 8  & $0.125\pm0.080$ & $0.280\pm0.051$ & $0.225\pm0.078$ \\
 & & 16 & $0.159\pm0.064$ & $0.180\pm0.062$ & $0.285\pm0.068$ \\
 & & 32 & $0.149\pm0.064$ & $0.201\pm0.057$ & $0.257\pm0.115$ \\
 & \multirow{3}{*}{Approx.} & 8  & $0.078\pm0.051$ & $0.197\pm0.082$ & $0.633\pm0.042$ \\
 & & 16 & $0.131\pm0.116$ & $0.231\pm0.096$ & $0.620\pm0.053$ \\
 & & 32 & $0.116\pm0.081$ & $0.246\pm0.108$ & $0.381\pm0.077$ \\
\bottomrule
\end{tabular}
\captionof{table}{\rv{S-SURE LPIPS, reported as mean $\pm$ standard deviation over ten deletion batches.}}
\label{tab:detailed-lpips}
\end{center}

\begin{center}
\centering
\small
\setlength{\tabcolsep}{1.2pt}
\begin{tabular}{@{}llrccc@{}}
\toprule
\rv{Data} & \rv{Regime} & \rv{$n$} & \rv{FC} & \rv{ConvNet} & \rv{ResNet18} \\
\midrule
\multirow{6}{*}{\rv{C10}} & \multirow{3}{*}{\rv{Exact+O}} & \rv{8}  & \rv{$0.328\pm0.060$} & \rv{$0.225\pm0.172$} & \rv{$0.181\pm0.039$} \\
 & & \rv{16} & \rv{$0.455\pm0.070$} & \rv{$0.388\pm0.088$} & \rv{$0.179\pm0.040$} \\
 & & \rv{32} & \rv{$0.411\pm0.052$} & \rv{$0.354\pm0.111$} & \rv{$0.149\pm0.113$} \\
 & \multirow{3}{*}{\rv{Approx.}} & \rv{8}  & \rv{$0.239\pm0.062$} & \rv{$0.262\pm0.116$} & \rv{$0.313\pm0.099$} \\
 & & \rv{16} & \rv{$0.232\pm0.075$} & \rv{$0.459\pm0.067$} & \rv{$0.225\pm0.057$} \\
 & & \rv{32} & \rv{$0.321\pm0.090$} & \rv{$0.210\pm0.070$} & \rv{$0.230\pm0.067$} \\
\midrule
\multirow{6}{*}{\rv{STL10}} & \multirow{3}{*}{\rv{Exact+O}} & \rv{8}  & \rv{$0.893\pm0.071$} & \rv{$0.799\pm0.116$} & \rv{$0.889\pm0.114$} \\
 & & \rv{16} & \rv{$0.776\pm0.109$} & \rv{$1.179\pm0.109$} & \rv{$0.868\pm0.090$} \\
 & & \rv{32} & \rv{$1.288\pm0.071$} & \rv{$1.173\pm0.119$} & \rv{$0.938\pm0.070$} \\
 & \multirow{3}{*}{\rv{Approx.}} & \rv{8}  & \rv{$0.862\pm0.123$} & \rv{$0.891\pm0.071$} & \rv{$0.658\pm0.055$} \\
 & & \rv{16} & \rv{$0.713\pm0.110$} & \rv{$0.689\pm0.066$} & \rv{$0.696\pm0.064$} \\
 & & \rv{32} & \rv{$0.891\pm0.162$} & \rv{$1.288\pm0.074$} & \rv{$0.607\pm0.069$} \\
\midrule
\multirow{6}{*}{\rv{C100}} & \multirow{3}{*}{\rv{Exact+O}} & \rv{8}  & \rv{$0.457\pm0.133$} & \rv{$0.205\pm0.049$} & \rv{$0.227\pm0.085$} \\
 & & \rv{16} & \rv{$0.301\pm0.095$} & \rv{$0.224\pm0.079$} & \rv{$0.207\pm0.067$} \\
 & & \rv{32} & \rv{$0.281\pm0.080$} & \rv{$0.200\pm0.077$} & \rv{$0.197\pm0.069$} \\
 & \multirow{3}{*}{\rv{Approx.}} & \rv{8}  & \rv{$0.299\pm0.106$} & \rv{$0.251\pm0.082$} & \rv{$0.228\pm0.098$} \\
 & & \rv{16} & \rv{$0.333\pm0.116$} & \rv{$0.223\pm0.090$} & \rv{$0.185\pm0.049$} \\
 & & \rv{32} & \rv{$0.356\pm0.128$} & \rv{$0.241\pm0.085$} & \rv{$0.242\pm0.053$} \\
\bottomrule
\end{tabular}
\captionof{table}{\rv{Per-dataset Hu-UIA LPIPS, reported as mean $\pm$ standard deviation over ten deletion batches.}}
\label{tab:detailed-hu-lpips}
\end{center}

\begin{center}
\centering
\small
\setlength{\tabcolsep}{1.2pt}
\begin{tabular}{@{}llrccc@{}}
\toprule
\rv{Data} & \rv{Regime} & \rv{$n$} & \rv{FC} & \rv{ConvNet} & \rv{ResNet18} \\
\midrule
\multirow{6}{*}{\rv{C10}} & \multirow{3}{*}{\rv{Exact+O}} & \rv{8}  & \rv{$0.308\pm0.066$} & \rv{$0.317\pm0.076$} & \rv{$0.329\pm0.071$} \\
 & & \rv{16} & \rv{$0.196\pm0.057$} & \rv{$0.250\pm0.079$} & \rv{$0.359\pm0.071$} \\
 & & \rv{32} & \rv{$0.201\pm0.053$} & \rv{$0.249\pm0.061$} & \rv{$0.331\pm0.062$} \\
 & \multirow{3}{*}{\rv{Approx.}} & \rv{8}  & \rv{$0.296\pm0.099$} & \rv{$0.278\pm0.100$} & \rv{$0.311\pm0.049$} \\
 & & \rv{16} & \rv{$0.227\pm0.031$} & \rv{$0.267\pm0.071$} & \rv{$0.339\pm0.058$} \\
 & & \rv{32} & \rv{$0.178\pm0.064$} & \rv{$0.301\pm0.082$} & \rv{$0.342\pm0.057$} \\
\midrule
\multirow{6}{*}{\rv{STL10}} & \multirow{3}{*}{\rv{Exact+O}} & \rv{8}  & \rv{$0.726\pm0.068$} & \rv{$0.698\pm0.074$} & \rv{$0.869\pm0.151$} \\
 & & \rv{16} & \rv{$0.636\pm0.063$} & \rv{$0.645\pm0.102$} & \rv{$0.796\pm0.088$} \\
 & & \rv{32} & \rv{$0.698\pm0.070$} & \rv{$0.733\pm0.117$} & \rv{$0.890\pm0.076$} \\
 & \multirow{3}{*}{\rv{Approx.}} & \rv{8}  & \rv{$0.600\pm0.140$} & \rv{$0.822\pm0.072$} & \rv{$0.688\pm0.057$} \\
 & & \rv{16} & \rv{$0.694\pm0.079$} & \rv{$0.712\pm0.073$} & \rv{$0.734\pm0.100$} \\
 & & \rv{32} & \rv{$0.675\pm0.069$} & \rv{$0.607\pm0.073$} & \rv{$0.816\pm0.111$} \\
\midrule
\multirow{6}{*}{\rv{C100}} & \multirow{3}{*}{\rv{Exact+O}} & \rv{8}  & \rv{$0.254\pm0.063$} & \rv{$0.256\pm0.108$} & \rv{$0.258\pm0.072$} \\
 & & \rv{16} & \rv{$0.255\pm0.066$} & \rv{$0.244\pm0.078$} & \rv{$0.290\pm0.105$} \\
 & & \rv{32} & \rv{$0.264\pm0.068$} & \rv{$0.269\pm0.077$} & \rv{$0.286\pm0.098$} \\
 & \multirow{3}{*}{\rv{Approx.}} & \rv{8}  & \rv{$0.244\pm0.068$} & \rv{$0.258\pm0.039$} & \rv{$0.305\pm0.069$} \\
 & & \rv{16} & \rv{$0.220\pm0.067$} & \rv{$0.300\pm0.087$} & \rv{$0.118\pm0.035$} \\
 & & \rv{32} & \rv{$0.242\pm0.068$} & \rv{$0.278\pm0.108$} & \rv{$0.326\pm0.096$} \\
\bottomrule
\end{tabular}
\captionof{table}{\rv{Per-dataset HRec LPIPS, reported as mean $\pm$ standard deviation over ten deletion batches.}}
\label{tab:detailed-hrec-lpips}
\end{center}

\subsection{\rv{Frobenius regularization statistics}}\label{sec:supp-frobenius-statistics}
\rv{We next examine whether the gains over the unregularized variant persist across datasets and deletion-batch sizes. Tables~\ref{tab:frobenius-convnet} and~\ref{tab:frobenius-resnet} provide the per-setting statistics behind the regularization results summarized in the main paper. Values are mean $\pm$ standard deviation over ten deletion batches, and adjusted $p$-values use two-sided Welch tests with Holm--Bonferroni correction.}
\begin{center}
\centering
\small
\setlength{\tabcolsep}{2pt}
\begin{tabular}{@{}lrccc@{}}
\toprule
\rv{Data} & \rv{$n$} & \rv{Frob.} & \rv{w/o Frob.} & \rv{$p_{\mathrm{adj}}$} \\
\midrule
\rv{C10}  & \rv{8}  & \rv{$13.08\pm0.204$} & \rv{$11.86\pm0.187$} & \rv{$<0.001$} \\
 & \rv{16} & \rv{$11.23\pm0.402$} & \rv{$10.75\pm0.173$} & \rv{$0.009$} \\
 & \rv{32} & \rv{$10.99\pm0.395$} & \rv{$10.93\pm0.418$} & \rv{$0.745$} \\
\rv{C100} & \rv{8}  & \rv{$11.61\pm0.347$} & \rv{$10.50\pm0.286$} & \rv{$<0.001$} \\
 & \rv{16} & \rv{$10.88\pm0.271$} & \rv{$10.35\pm0.318$} & \rv{$0.003$} \\
 & \rv{32} & \rv{$10.71\pm0.763$} & \rv{$8.59\pm0.912$} & \rv{$<0.001$} \\
\rv{STL10} & \rv{8}  & \rv{$14.69\pm0.930$} & \rv{$12.04\pm1.072$} & \rv{$<0.001$} \\
 & \rv{16} & \rv{$12.42\pm0.587$} & \rv{$11.29\pm0.642$} & \rv{$0.003$} \\
 & \rv{32} & \rv{$11.51\pm0.173$} & \rv{$11.19\pm0.141$} & \rv{$0.001$} \\
\bottomrule
\end{tabular}
\captionof{table}{\rv{ConvNet PSNR (dB) with and without Frobenius regularization under Approx.}}
\label{tab:frobenius-convnet}
\end{center}

\begin{center}
\centering
\small
\setlength{\tabcolsep}{2pt}
\begin{tabular}{@{}lrccc@{}}
\toprule
\rv{Data} & \rv{$n$} & \rv{Frob.} & \rv{w/o Frob.} & \rv{$p_{\mathrm{adj}}$} \\
\midrule
\rv{C10}  & \rv{8}  & \rv{$10.79\pm0.187$} & \rv{$9.86\pm0.162$} & \rv{$<0.001$} \\
 & \rv{16} & \rv{$10.65\pm0.214$} & \rv{$9.01\pm0.241$} & \rv{$<0.001$} \\
 & \rv{32} & \rv{$9.33\pm0.263$} & \rv{$8.67\pm0.228$} & \rv{$<0.001$} \\
\rv{C100} & \rv{8}  & \rv{$10.55\pm0.083$} & \rv{$10.38\pm0.096$} & \rv{$0.001$} \\
 & \rv{16} & \rv{$10.43\pm0.112$} & \rv{$10.19\pm0.127$} & \rv{$0.001$} \\
 & \rv{32} & \rv{$10.00\pm0.058$} & \rv{$9.89\pm0.071$} & \rv{$0.001$} \\
\rv{STL10} & \rv{8}  & \rv{$11.70\pm0.214$} & \rv{$11.13\pm0.263$} & \rv{$<0.001$} \\
 & \rv{16} & \rv{$10.72\pm0.148$} & \rv{$10.34\pm0.173$} & \rv{$<0.001$} \\
 & \rv{32} & \rv{$10.37\pm0.041$} & \rv{$10.28\pm0.052$} & \rv{$0.001$} \\
\bottomrule
\end{tabular}
\captionof{table}{\rv{ResNet18 PSNR (dB) with and without Frobenius regularization under Approx.}}
\label{tab:frobenius-resnet}
\end{center}

\rv{For ConvNet, Frobenius improves PSNR by $0.06$--$2.65$ dB across ten Approx. deletion batches, with eight of nine differences being significant. For ResNet18, the improvement is $0.09$--$1.64$ dB. All nine ResNet18 differences remain significant after Holm--Bonferroni correction, although five gains are below $0.4$ dB. For reference, the CIFAR10--FC comparison summarized in the main paper gives a $6.72$ dB gain at $n=8$. Together, these results indicate that Frobenius generally improves recovery, although its benefit is smaller for deeper models.}

\subsection{\rv{Robustness to non-forget signal}}
\rv{We then evaluate robustness when the observed update contains non-forget signal. We scale the empirical residual $N$ from $+20$ to $-10$ dB, where $0$ dB gives the non-forget and estimated forget components equal Frobenius norms. Native denotes the unscaled empirical residual. Table~\ref{tab:nonforget-signal} reports Hungarian-matched absolute source cosine before feature inversion.}

\begin{table}[!htbp]
\centering
\small
\setlength{\tabcolsep}{3pt}
\begin{tabular}{@{}lccc@{}}
\toprule
\rv{Signal level} & \rv{FC} & \rv{ConvNet} & \rv{ResNet18} \\
\midrule
\rv{Clean}    & \rv{$0.529\pm0.025$} & \rv{$0.548\pm0.033$} & \rv{$0.560\pm0.009$} \\
\rv{$+20$ dB} & \rv{$0.515\pm0.024$} & \rv{$0.494\pm0.031$} & \rv{$0.524\pm0.014$} \\
\rv{$+10$ dB} & \rv{$0.445\pm0.027$} & \rv{$0.415\pm0.023$} & \rv{$0.438\pm0.013$} \\
\rv{Native}   & \rv{$0.429\pm0.038$} & \rv{$0.374\pm0.025$} & \rv{$0.394\pm0.016$} \\
\rv{$+5$ dB}  & \rv{$0.416\pm0.032$} & \rv{$0.367\pm0.026$} & \rv{$0.387\pm0.017$} \\
\rv{$0$ dB}   & \rv{$0.379\pm0.020$} & \rv{$0.326\pm0.021$} & \rv{$0.326\pm0.027$} \\
\rv{$-5$ dB}  & \rv{$0.318\pm0.022$} & \rv{$0.284\pm0.017$} & \rv{$0.255\pm0.029$} \\
\rv{$-10$ dB} & \rv{$0.249\pm0.024$} & \rv{$0.227\pm0.019$} & \rv{$0.178\pm0.027$} \\
\bottomrule
\end{tabular}
\caption{\rv{Matched source cosine for $n=16$ on CIFAR10 under non-forget contamination, reported as mean $\pm$ standard deviation over ten deletion batches.}}
\label{tab:nonforget-signal}
\end{table}

\rv{Table~\ref{tab:nonforget-signal} shows that cosine decreases by approximately $28\%$, $41\%$, and $42\%$ from the clean FC, ConvNet, and ResNet18 values at $0$ dB, respectively. All three architectures remain above half of their clean cosine at $0$ dB. ResNet18 falls below this level between $0$ and $-5$ dB, while FC and ConvNet fall below it between $-5$ and $-10$ dB. These results indicate that non-forget contamination reduces source recovery before feature inversion, with ResNet18 reaching the half-cosine threshold earlier than FC and ConvNet.}

\subsection{Feature and semantic leakage metrics}
\rv{We next expand the compact feature and semantic leakage results from the main paper. All approximate-regime results use the same 20-step GDA procedure described in Section~\ref{sec:supp-models-data-unlearning}. Tables~\ref{tab:supp-feature-recovery-full} and~\ref{tab:supp-semantic-leakage-full} report the complete ConvNet feature-recovery, classification, and record-linkage metrics.}

\begin{table}[!htbp]
\centering
\small
\setlength{\tabcolsep}{3pt}
\begin{tabular}{@{}llcc@{}}
\toprule
\textbf{Data/$n$} & \textbf{Metric} & \textbf{Approx.} & \textbf{Exact+O} \\
\midrule
\multirow{3}{*}{C10/8} & Cos. & $0.457\pm0.246$ & $0.455\pm0.373$ \\
 & NMSE & $0.671\pm0.212$ & $0.562\pm0.303$ \\
 & $R^2$ & $0.269\pm0.232$ & $0.344\pm0.350$ \\
\multirow{3}{*}{C10/32} & Cos. & $0.306\pm0.136$ & $0.310\pm0.175$ \\
 & NMSE & $0.814\pm0.096$ & $0.749\pm0.105$ \\
 & $R^2$ & $0.112\pm0.103$ & $0.127\pm0.119$ \\
\multirow{3}{*}{C100/8} & Cos. & $0.469\pm0.185$ & $0.440\pm0.255$ \\
 & NMSE & $0.682\pm0.160$ & $0.643\pm0.212$ \\
 & $R^2$ & $0.253\pm0.174$ & $0.257\pm0.245$ \\
\multirow{3}{*}{C100/32} & Cos. & $0.295\pm0.125$ & $0.290\pm0.132$ \\
 & NMSE & $0.817\pm0.092$ & $0.783\pm0.082$ \\
 & $R^2$ & $0.103\pm0.100$ & $0.101\pm0.089$ \\
\multirow{3}{*}{STL10/8} & Cos. & $0.499\pm0.262$ & $0.499\pm0.375$ \\
 & NMSE & $0.572\pm0.207$ & $0.500\pm0.292$ \\
 & $R^2$ & $0.316\pm0.245$ & $0.387\pm0.357$ \\
\multirow{3}{*}{STL10/32} & Cos. & $0.320\pm0.145$ & $0.333\pm0.198$ \\
 & NMSE & $0.734\pm0.097$ & $0.685\pm0.121$ \\
 & $R^2$ & $0.123\pm0.107$ & $0.150\pm0.139$ \\
\bottomrule
\end{tabular}
\caption{\rv{Complete ConvNet feature-recovery metrics over ten deletion batches.}}
\label{tab:supp-feature-recovery-full}
\end{table}

\begin{table}[!htbp]
\centering
\small
\setlength{\tabcolsep}{2pt}
\begin{tabular}{@{}lcccc@{}}
\toprule
\textbf{Data/$n$} & \textbf{T1 A/E} & \textbf{T5 A/E} & \textbf{R@1 A/E} & \textbf{R@5 A/E} \\
\midrule
C10/8    & 17.50/17.50 & 62.50/73.75 & 45.00/51.25 & 61.25/61.25 \\
C10/32   & 12.50/10.63 & 53.13/54.06 & 25.00/36.88 & 40.94/51.56 \\
C100/8   & 2.50/1.25   & 8.75/6.25   & 55.00/50.00 & 75.00/70.00 \\
C100/32  & 0.94/1.56   & 7.50/6.25   & 14.69/28.75 & 28.13/46.88 \\
STL10/8  & 12.50/25.00 & 58.75/70.00 & 61.25/56.25 & 76.25/66.25 \\
STL10/32 & 14.06/10.94 & 55.94/63.75 & 41.88/38.13 & 55.63/56.56 \\
\bottomrule
\end{tabular}
\caption{\rv{Complete ConvNet classification and record-linkage metrics over ten deletion batches. C10 and C100 denote CIFAR10 and CIFAR100, respectively. A/E denotes Approx./Exact+O, and all values are percentages.}}
\label{tab:supp-semantic-leakage-full}
\end{table}

\rv{Together, Tables~\ref{tab:supp-feature-recovery-full} and~\ref{tab:supp-semantic-leakage-full} show that larger deletion batches reduce feature recovery and record linkage without eliminating either form of leakage across datasets or regimes.}

\subsection{Deletion-count misspecification}
\rv{Finally, Table~\ref{tab:count-misestimation} complements the rank-based estimate in Section~\ref{sec:supp-count-estimation} by controlling the count supplied to the attack. The table aggregates ten batches per setting with $1{,}000$ ICA iterations each, and cosine similarity is averaged over evaluation-matched components. Deletion-count misspecification produces a predictable trade-off rather than a binary failure. Underestimation caps coverage at $\hat n/n$ ($75\%$ or $87.5\%$), whereas overestimation preserves full coverage but lowers the maximum possible precision to $88.9\%$ or $80\%$ by introducing extra components. The slightly higher matched cosine under some incorrect counts results from having fewer or more candidates during evaluation-time Hungarian matching and should not be interpreted as improved attack quality. The exact count remains the cleanest and most interpretable setting.}

\begin{table}[!htbp]
\centering
\small
\setlength{\tabcolsep}{3pt}
\begin{tabular}{rrrrr}
\toprule
$n$ & $\hat n$ & Coverage & Precision UB & Cosine \\
\midrule
8  & 6  & 0.750 & 1.000 & 0.527 \\
8  & 7  & 0.875 & 1.000 & 0.509 \\
8  & 8  & 1.000 & 1.000 & 0.480 \\
8  & 9  & 1.000 & 0.889 & 0.508 \\
8  & 10 & 1.000 & 0.800 & 0.530 \\
32 & 24 & 0.750 & 1.000 & 0.351 \\
32 & 28 & 0.875 & 1.000 & 0.334 \\
32 & 32 & 1.000 & 1.000 & 0.317 \\
32 & 36 & 1.000 & 0.889 & 0.331 \\
32 & 40 & 1.000 & 0.800 & 0.343 \\
\bottomrule
\end{tabular}
\caption{\rv{Deletion-count misspecification over 400 ICA runs across CIFAR10, STL10, and both leakage regimes.}}
\label{tab:count-misestimation}
\end{table}

\subsection{Additional qualitative results}
\begin{figure}[!htbp]
    \centering
    \includegraphics[width=0.98\linewidth]{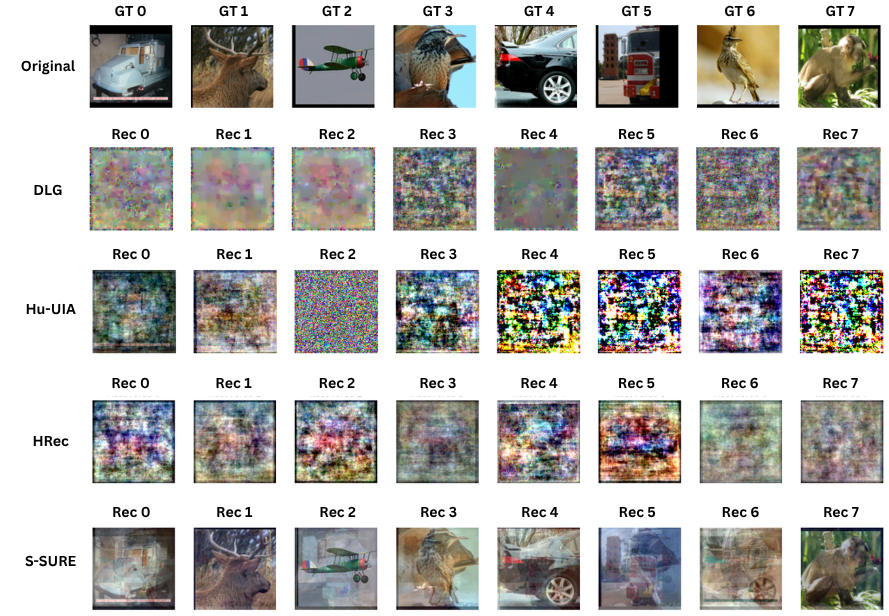}
    \caption{A subset of images reconstructed under Exact+O. \textit{GT} denotes ground truth and \textit{Rec} denotes reconstruction. The methods are adapted DLG, Hu-UIA, HRec, and full S-SURE, with batch size $8$ on STL10--FC.}
    \label{fig:compare-recovered-images-stl10-fc2-exact}
\end{figure}

\rv{We conclude with qualitative examples that complement the reconstruction metrics above. Figure~\ref{fig:compare-recovered-images-stl10-fc2-exact} compares methods under Exact+O, whose signal can contain representation drift between the original and retrained models. Adapted DLG and Hu-UIA are dominated by noise, while HRec retains limited structure in some cases. S-SURE yields more recognizable samples, consistent with the quantitative results.}

\begin{figure}[!htbp]
    \centering
    \subfloat[ConvNet\label{fig:stl10_conv2_batch16_exact}]{\includegraphics[width=0.98\linewidth]{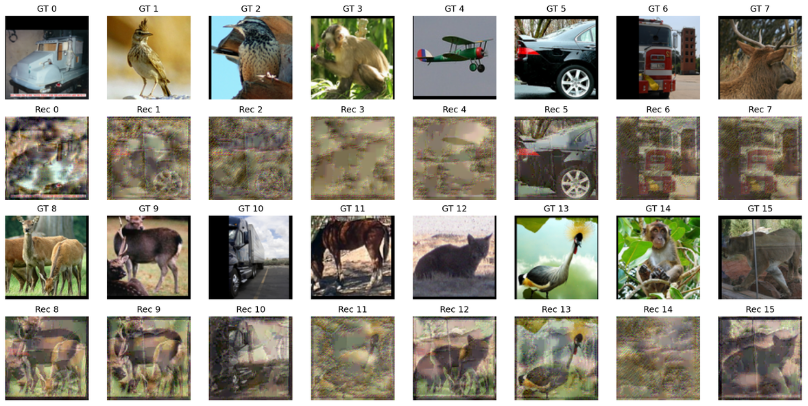}}
    \par\smallskip
    \subfloat[ResNet18\label{fig:stl10_resnet18_batch16_exact}]{\includegraphics[width=0.98\linewidth]{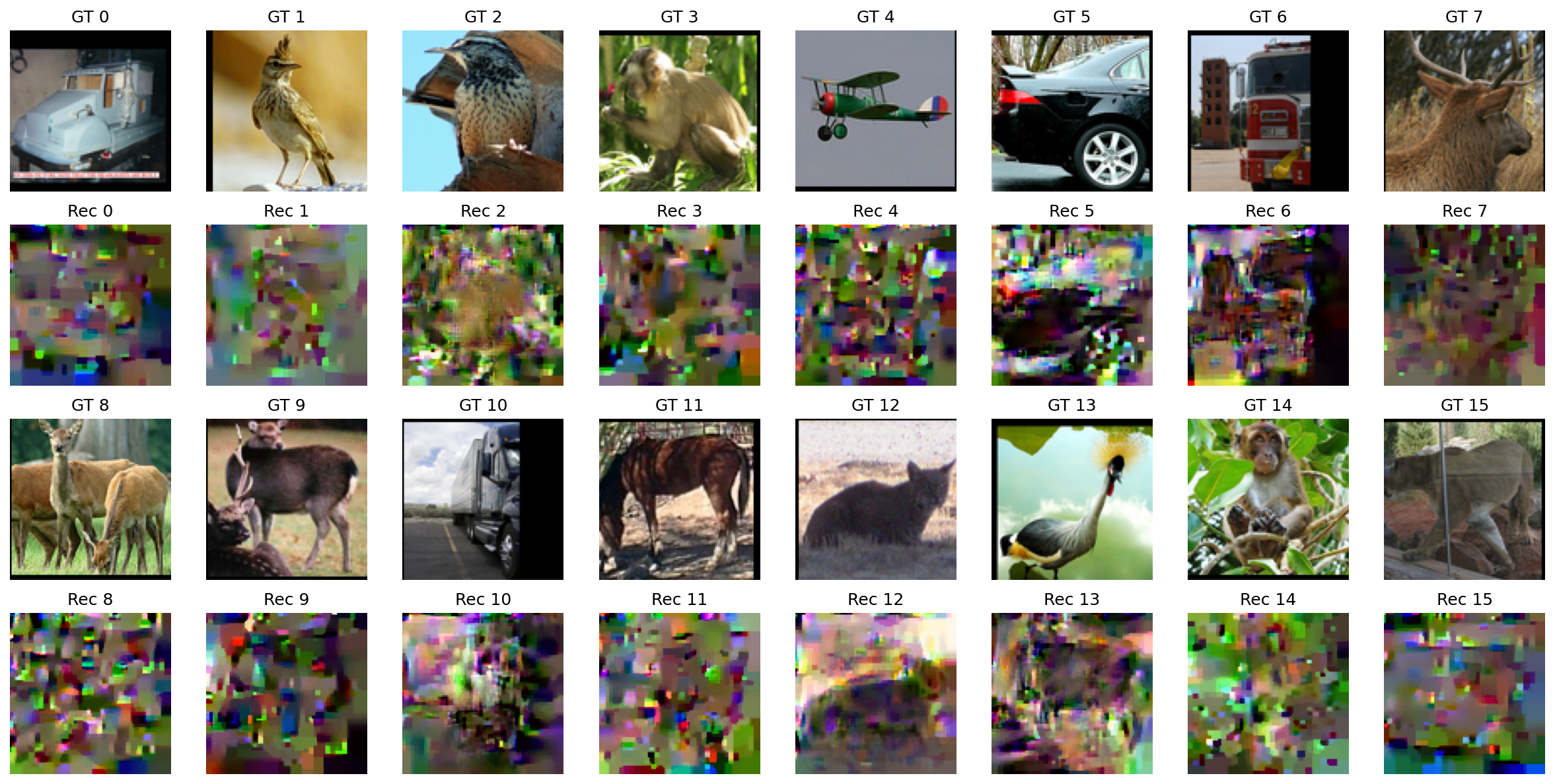}}
    \caption{Forgotten images reconstructed with a batch size of $16$ under Exact+O. The models used are ConvNet and ResNet18 on the STL10 dataset.}
    \label{fig:comparison_exact_unlearning_batch16}
\end{figure}

\rv{We next compare the deeper architectures under Exact+O in Figure~\ref{fig:comparison_exact_unlearning_batch16}. ConvNet retains recognizable structure in several samples, whereas the ResNet18 reconstructions are generally more distorted, consistent with Table~\ref{tab:detailed-mse}.}

\rv{Finally, Figures~\ref{fig:cifar100_fc2_batch32_approx} and~\ref{fig:cifar100_fc2_batch32_exact} show representative CIFAR100--FC reconstructions at batch size $32$. Several outputs retain visible color and shape structure in both regimes, while others contain substantial distortion.}

\begin{center}
    \centering
    \includegraphics[width=0.90\linewidth]{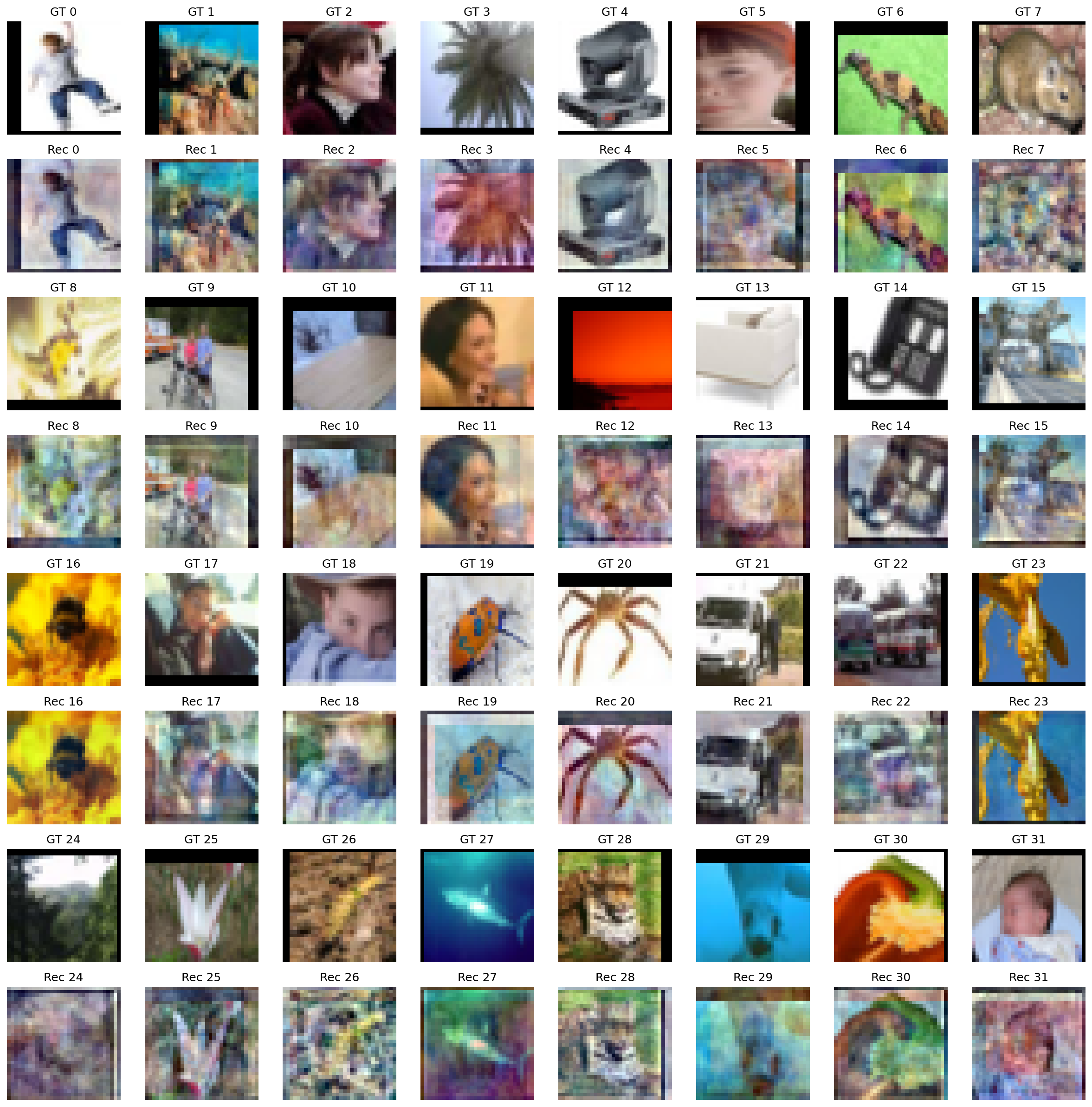}
    \captionof{figure}{\rv{Forgotten images reconstructed with a batch size of 32 under approximate unlearning using the FC model on CIFAR100.}}
    \label{fig:cifar100_fc2_batch32_approx}
\end{center}

\newpage

\begin{center}
    \centering
    \includegraphics[width=0.90\linewidth]{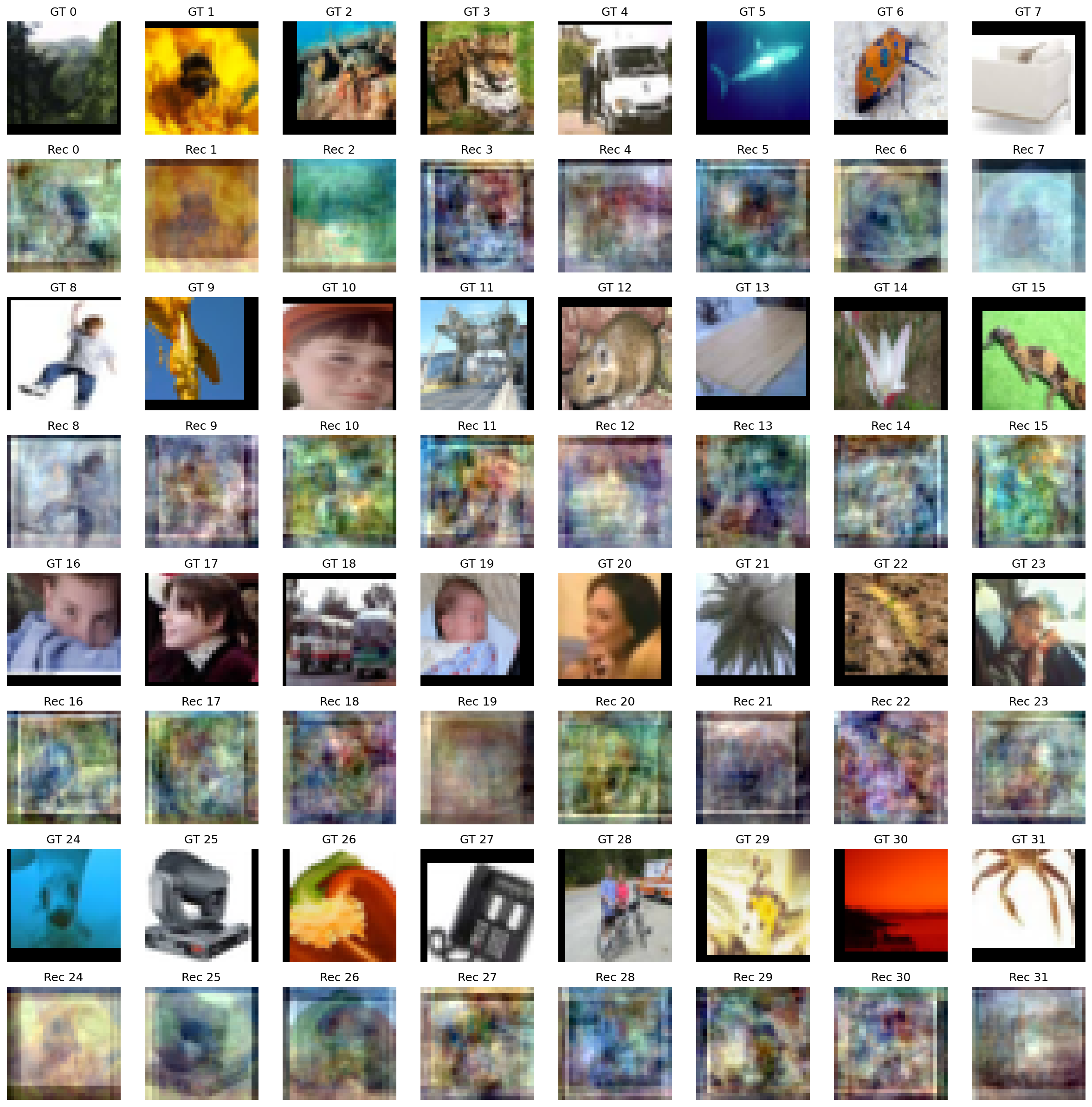}
    \captionof{figure}{\rv{Forgotten images reconstructed with a batch size of 32 under Exact+O using the FC model on CIFAR100.}}
    \label{fig:cifar100_fc2_batch32_exact}
\end{center}

\FloatBarrier

\SSUREAppendixFooter
\end{document}
}
\documentclass[letterpaper]{article} 
\usepackage{aaai2027}  
\usepackage[hyphens]{url}  
\usepackage{graphicx} 
\def\UrlFont{\rm}  
\usepackage{natbib}  
\usepackage{caption} 
\usepackage{booktabs}
\usepackage{amsmath}
\usepackage{amssymb}
\usepackage{multirow}
\usepackage{subfig}
\usepackage{xcolor}
\newcommand{\rv}[1]{\textcolor{black}{#1}}
\providecommand{\SSUREAfterPaper}{}
\usepackage{tikz}
\newcommand{\tmk}[1]{\tikz[remember picture,overlay,baseline]%
  \node[inner sep=0pt,outer sep=0pt,anchor=base west] (#1) {\strut};}

\title{S-SURE: Recovering Multiple Forgotten Samples from Noisy Machine Unlearning}

\author{
Hoang-Trung Le-Pham\textsuperscript{\rm 1,2},
Kim-Hung Le\textsuperscript{\rm 1,2}\corresponding
}

\affiliations{
\textsuperscript{\rm 1}University of Information Technology, Ho Chi Minh City, Vietnam\\
\textsuperscript{\rm 2}Vietnam National University, Ho Chi Minh City, Vietnam\\
trunglph@uit.edu.vn, hunglk@uit.edu.vn
}

\begin{document}

\maketitle

\begin{abstract}
Machine unlearning supports the right to be forgotten by removing the influence of sensitive training data from a deployed model upon request. However, adversaries can exploit unlearning artifacts, including checkpoint updates in approximate unlearning and aggregated gradient-derived signals in an exact-oracle setting, to reconstruct forgotten data. Existing unlearning inversion attacks struggle with batched deletions because per-sample contributions are aggregated, while approximation error and representation drift further degrade recovery. We propose S-SURE, an unlearning inversion attack that formulates multi-sample recovery as a noisy Blind Source Separation problem. S-SURE applies ICA to separate per-sample feature contributions and uses a Frobenius regularizer on the effective unmixing operator to empirically stabilize optimization, as reflected in more consistent downstream reconstruction in both the evaluated approximate-checkpoint and exact-oracle regimes. Across the CIFAR10, CIFAR100, and STL10 benchmark datasets, with FC, ConvNet, and ResNet18 architectures, S-SURE enables source-wise \rv{recovery} for deletion batch sizes up to 32\rv{, although pixel fidelity is limited for ConvNet and ResNet18}. It achieves average relative PSNR improvements over the strongest baseline of $77.6\%$, $33.3\%$, and $14.7\%$ for FC, ConvNet, and ResNet18 under the exact-oracle regime, and $75.3\%$, $23.5\%$, and $10.0\%$, respectively, under approximate unlearning. Frobenius regularization \rv{yields} an absolute PSNR gain of up to \rv{$6.72$ dB} in our experiments.
\end{abstract}

\begin{links}
\link{Code}{https://github.com/Trunkg0d/S-SURE}
\end{links}

\section{Introduction}

When a user invokes the right to be forgotten, an MLaaS provider hosting their data must run an unlearning procedure to remove that user's influence from a deployed model and replace the original model with the unlearned version on its serving infrastructure. Regulations such as the General Data Protection Regulation (GDPR) \cite{GDPR2016} and the California Consumer Privacy Act (CCPA) \cite{CCPA2018} have been put into effect, granting users rights over their personal data. To meet this requirement, machine unlearning (MU) has emerged, allowing for the removal of the influence of a subset of data from a trained ML model \cite{wang2024machineunlearningcomprehensivesurvey,guo2023certifieddataremovalmachine}. However, the privacy implications of MU methods remain insufficiently understood \rv{ \cite{10.1145/3460120.3484756}}. To assess the privacy risks of these methods, researchers have turned their attention to unlearning inversion attacks (UIAs) \cite{p2025secureforgettinglinkingmachine,hu2024learnwantunlearnunlearning,bertran2024reconstructionattacksmachineunlearning,zhou2025modelinversionattackfederated}. These attacks aim to test whether the unlearned data can be recovered, thereby exposing potential privacy vulnerabilities associated with MU.

\begin{figure}[h!]
    \centering
    \rv{\includegraphics[width=\linewidth]{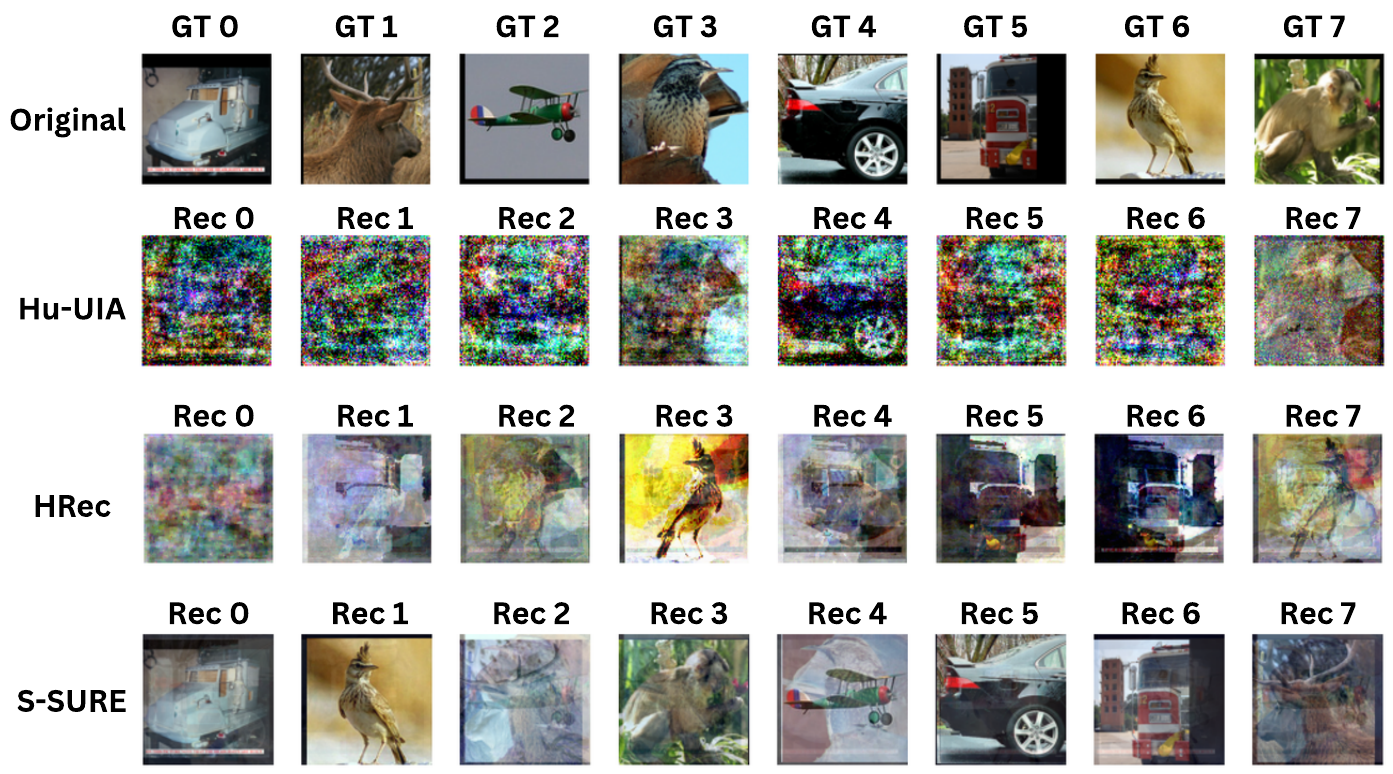}}
    \caption{Reconstructions of eight STL10 samples using the FC model in approximate regime. \textit{GT} denotes ground truth.}
    \label{fig:UIA_Intro}
\end{figure}

\textbf{What current UIAs miss:} Recent works \cite{hu2024learnwantunlearnunlearning,bertran2024reconstructionattacksmachineunlearning,zhou2025modelinversionattackfederated} show that unlearning artifacts can reveal information about removed data. In approximate unlearning, this artifact is naturally exposed as the checkpoint update between the original and unlearned models; in the stronger exact-oracle setting considered later, the attacker additionally receives an aggregated gradient-derived signal. While prior work demonstrates the feasibility of UIAs, it also highlights two challenges in realistic batched deletion workflows. First, deletion requests are often processed in \textbf{batches}, so the observed signal combines information from multiple forgotten samples and makes individual recovery increasingly difficult~\cite{hu2024learnwantunlearnunlearning}. Second, the observed signal is \textbf{noisy} because approximate updates accumulate approximation error, while exact-oracle gradient differences can include representation drift between the original and retrained models. Both challenges degrade existing UIA methods (Figure~\ref{fig:UIA_Intro}).

\textbf{Why existing approaches fall short:} The limitations of current UIAs \cite{hu2024learnwantunlearnunlearning,bertran2024reconstructionattacksmachineunlearning,zhou2025modelinversionattackfederated} stem from their underlying reconstruction approaches. In particular, Hu-UIA \cite{hu2024learnwantunlearnunlearning} and FUIA \cite{zhou2025modelinversionattackfederated} use an IG-style cosine gradient-matching objective \cite{10.5555/3495724.3497145}, treating the observed unlearning signal as a target gradient and optimizing dummy inputs to match it. \rv{However, their optimization becomes increasingly difficult as the batch size grows~\cite{shan2025geminiolanguageguidedgradientinversion,fang_iterative_2024,du2025sokgradientleakagefederated,10.5555/3495724.3497145}, making simultaneous recovery less stable.} Moreover, they struggle with noise in the observed unlearning signal, including approximation errors in approximate unlearning and representation drift in the exact-oracle signal. Such noise contaminates the observed signal and can prevent the attack from distinguishing between the source-aligned component and the noise, which results in poor feature recovery quality \cite{zhou2025modelinversionattackfederated}. To our knowledge, under the considered threat model, no existing attack jointly handles batched and noisy unlearning signals, which is the gap S-SURE addresses.

\textbf{Our approach:} In S-SURE, we model multi-sample unlearning inversion as a noisy Blind Source Separation (BSS) problem. The key observation is that the gradient at the first fully connected layer with respect to a forget set can be expressed as a linear combination of per-sample feature embeddings, and the observed unlearning signal can inherit this structure with an additive noise term, depending on whether it is an approximate checkpoint update or an exact-oracle gradient-derived signal. S-SURE recovers per-sample features by applying Independent Component Analysis (ICA) to the observed signal at this layer. To address the challenge of noise, we augment standard ICA with Frobenius-norm regularization on the effective operator $W_{\mathrm{eff}}$ to empirically stabilize ICA optimization under noisy signals. This regularization improves downstream reconstruction quality in both evaluated approximate-checkpoint and exact-oracle regimes. In sum, the key contributions are:
\begin{itemize}
    \item We propose S-SURE, a framework for multi-sample UIAs that reformulates the problem as a BSS task and adapts ICA-based separation to disaggregate aggregated unlearning signals under the approximate-checkpoint and exact-oracle regimes. By separating per-sample feature contributions from the aggregated signal, S-SURE enables source-wise recovery.

    \item We show that standard ICA separation is unstable on noisy unlearning signals, and a simple Frobenius penalty on the effective unmixing operator acts as a minimum-norm selection among signal-preserving separations, lowering a deterministic upper bound on residual amplification without sacrificing signal, and empirically yielding more consistent reconstruction across both approximate-checkpoint and exact-oracle regimes.

    \item Through experimentation, we show that S-SURE outperforms the strongest prior baseline selected independently for each evaluated configuration, with average relative PSNR improvements of $77.6\%$ (FC), $33.3\%$ (ConvNet), and $14.7\%$ (ResNet18) under exact-oracle, and $75.3\%$, $23.5\%$, and $10.0\%$ under approximate unlearning.
\end{itemize}

\section{Related Work}

MU removes the influence of selected training data from a learned model \cite{10488864,wang2024machineunlearningcomprehensivesurvey,9797378,9519428,gupta_adaptive_2021}. \rv{Existing methods are commonly divided into exact approaches, which target equivalence to retraining under an adopted unlearning guarantee but can incur substantial computational cost, and approximate approaches, which instead update an existing model to reduce this cost \cite{qui2026odfu}.}

Gradient inversion reconstructs training data by optimizing dummy inputs whose gradients match an observed target \cite{zhu2019deepleakagegradients,zhao2020idlgimproveddeepleakage,10.5555/3495724.3497145}. Batch aggregation, however, entangles per-sample contributions and makes individual recovery increasingly difficult as the batch size grows \cite{hu2024learnwantunlearnunlearning,kariyappa2022cocktailpartyattackbreaking}.

Unlearning inversion attacks exploit information exposed by unlearning to reconstruct forgotten data. One line of work recovers deleted samples directly from model states. HRec uses a second-order Taylor approximation to estimate the contribution of a deleted sample and demonstrates reconstruction for comparatively simple predictive models such as linear and ridge regression \cite{bertran2024reconstructionattacksmachineunlearning}. A second line adapts gradient matching to deep models. Hu-UIA interprets the parameter difference induced by unlearning as a gradient-like target and optimizes dummy inputs against it \cite{hu2024learnwantunlearnunlearning}. Moreover, in federated settings, FUIA \rv{studies leakage from observable parameter updates} \cite{zhou2025modelinversionattackfederated}. Recent federated-unlearning attacks exploit gradient-discrepancy channels, sometimes with auxiliary data or public priors \cite{zhang2025verifiablyforgottengradientdifferences,Ju2025DRAGDAF}; these assumptions differ from \rv{our checkpoint-only regime}.

Across these lines of work, batched reconstruction is addressed through generative priors or signal separation. Generative priors reduce the pixel-level search space but require auxiliary data or a matched generator and can be sensitive to distribution shift \cite{jeon2021gradientinversiongenerativeimage,9156705,nguyen2023rethinkingmodelinversionattacks,kariyappa2022cocktailpartyattackbreaking}. Signal-separation methods instead exploit algebraic structure in aggregated gradients: tensor approaches establish recovery under suitable identifiability conditions, while CPA casts fully connected-layer gradients as linear mixtures and applies ICA \cite{pmlr-v206-wang23g,kariyappa2022cocktailpartyattackbreaking}\rv{, and SPEAR exploits low-rank structure and ReLU-induced sparsity to invert an exact batch gradient at a fully connected ReLU layer \cite{NEURIPS2024_c13cd7fe}}. However, these methods target conventional gradients, whereas checkpoint-based UIAs neither explicitly separate multiple forgotten samples nor model residual noise. Our contribution is to transplant this separation to the unlearning setting, where the observation is a checkpoint difference or exact-oracle gradient difference carrying an additive noise term absent from CPA's clean-gradient channel. This residual tightens the identifiability regime and accounts for our more modest evaluated batch sizes.

\section{Threat model}

\begin{figure*}[h]
    \centering
    \includegraphics[width=0.87\linewidth]{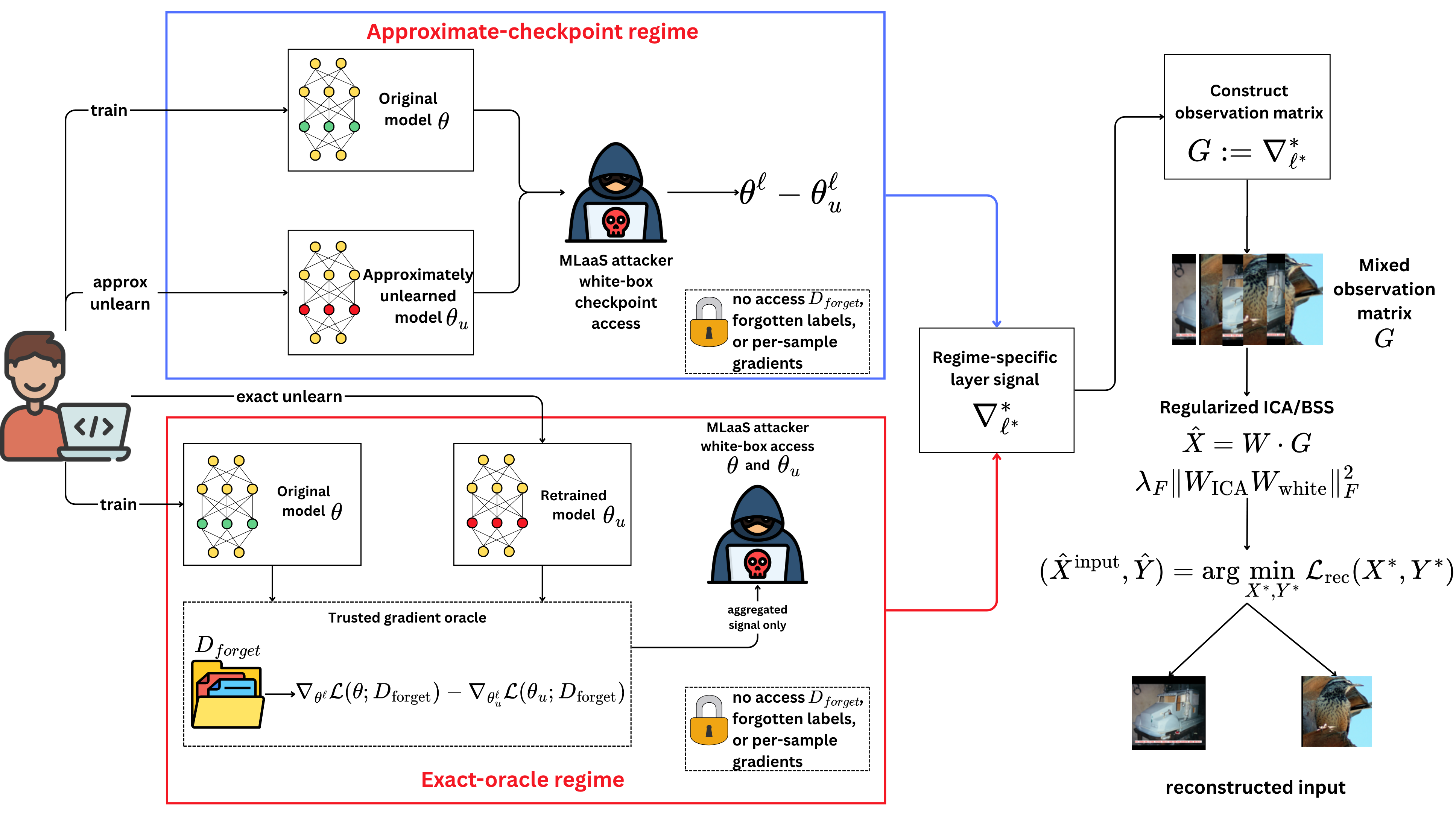}
    \caption{Threat regimes and the S-SURE pipeline. Approximate access exposes $\theta^\ell-\theta_u^\ell$, and exact-oracle exposes a one-time aggregated gradient difference. S-SURE constructs $G$, separates per-sample features, and reconstructs the forgotten inputs.}
    \label{fig:threat-model}
\end{figure*}

\begin{table}[t]
\centering
\small
\setlength{\tabcolsep}{2pt}
\begin{tabular}{@{}p{0.58\linewidth}p{0.15\linewidth}p{0.17\linewidth}@{}}
\toprule
\rv{Information} & \rv{Approx.} & \rv{Exact+O} \\
\midrule
\rv{Model architecture} & \rv{Yes} & \rv{Yes} \\
\rv{Pre-/post-unlearning checkpoints} & \rv{Yes} & \rv{Yes} \\
\rv{\mbox{Aggregate gradient-derived signal}} & \rv{No} & \rv{Yes} \\
\rv{Training dataset $D$} & \rv{No} & \rv{No} \\
\rv{Forget set $D_{\mathrm{forget}}$} & \rv{No} & \rv{No} \\
\rv{Auxiliary in-distribution data} & \rv{No} & \rv{No} \\
\rv{Forgotten labels} & \rv{No} & \rv{No} \\
\rv{Unlearning details required} & \rv{No} & \rv{No} \\
\rv{Deletion count $n$ assumed known} & \rv{Yes} & \rv{Yes} \\
\bottomrule
\end{tabular}
\caption{\rv{Attacker knowledge in the approximate-checkpoint (Approx.) and exact-oracle (Exact+O) regimes.}}
\label{tab:attacker-knowledge}
\end{table}

\paragraph{Attacker's role and knowledge}
We consider a standard Machine Learning as a Service (MLaaS) scenario in Figure~\ref{fig:threat-model}, where the adversary is the MLaaS provider and is honest-but-curious. The provider performs its hosting and model-replacement duties correctly but may analyze artifacts exposed by that workflow. In the approximate-checkpoint regime, the model developer uploads an original model $\theta$ and later supplies an approximately unlearned model $\theta_u$. During replacement, the provider can retain both snapshots and compute the layer-wise parameter update $\Delta\theta^\ell=\theta^\ell-\theta_u^\ell$. In the exact-oracle regime, the developer independently retrains $\theta_u$, while a trusted audit service releases the single aggregate signal defined below. The attacker does not initiate additional training, alter the unlearning procedure, or directly access raw private samples.

\paragraph{Attacker's capabilities}
In both regimes, the attacker has white-box access to $\theta$, $\theta_u$, and the model architecture and knows the deletion-batch cardinality from request metadata or audit logs. \rv{The remaining knowledge assumptions are summarized in Table~\ref{tab:attacker-knowledge}.}

For approximate unlearning, $\theta_u$ is produced by a gradient-based update procedure. The attacker need not know the procedure's exact hyperparameters, but the observed layer update must contain a measurable source-aligned component. Thus, access to two arbitrary checkpoints alone is not sufficient for S-SURE. This observation channel exists only when the provider can access both model versions during replacement, rollback, audit, or versioned storage.

For exact unlearning, we consider the stronger layer-wise aggregated-gradient oracle $\mathcal{O}_{\ell}(\vartheta,D_{\mathrm{forget}})=\nabla_{\vartheta^\ell}\mathcal{L}(\vartheta;D_{\mathrm{forget}})$. The trusted service performs one authorized evaluation on the fixed pair $(\theta,\theta_u)$ and releases only $G_{\mathrm{oracle}}=\mathcal{O}_{\ell^*}(\theta,D_{\mathrm{forget}})-\mathcal{O}_{\ell^*}(\theta_u,D_{\mathrm{forget}})$ at the attacked layer $\ell^*$. The attacker cannot obtain either constituent gradient separately or issue repeated or adaptive oracle queries. This release is strictly stronger than ordinary checkpoint access. Accordingly, the exact-oracle results do not constitute a checkpoint-only attack on independently retrained models.

\paragraph{Attacker's goals and success criteria}
In both regimes, the attacker aims to recover individual feature embeddings and reconstruct samples from $D_{\mathrm{forget}}$ using the respective observed signal. We assess success using reconstruction and semantic-leakage metrics, together with qualitative visual inspection. Approximate-checkpoint and exact-oracle results are reported separately because the latter assumes a stronger leakage channel.

\section{Methodology}
\subsection{Problem statement}\label{sec:problem-statement}
Let $D$ denote the training dataset, $D_{\mathrm{forget}}\subset D$ the hidden forget set, and $\theta$ and $\theta_u$ be the original and unlearned model parameters. Given the model architecture, the deletion batch size $n$, and the regime-specific observation defined below, S-SURE seeks an unordered set of $n$ reconstructions corresponding to the forgotten samples. The observed signal aggregates source-aligned contributions from all $n$ samples in $D_{\mathrm{forget}}$ \cite{hu2024learnwantunlearnunlearning}.

The attack proceeds in three stages. It constructs an observation matrix $G$ at the first fully connected layer, separates $G$ into per-sample features using regularized ICA, and applies feature inversion when the selected layer operates on latent features rather than pixels.

\subsection{Observed-signal construction}\label{sec:gradient-estimation}
We construct $G$ from the layer-wise signal exposed in each leakage regime. Applying ICA to a model-wide parameter update is impractical because of its dimensionality, so S-SURE uses the first fully connected layer $\ell^*$. At this layer, each neuron-wise weight gradient is a linear combination of the layer inputs, providing the matrix structure required by ICA \cite{kariyappa2022cocktailpartyattackbreaking}. For a target layer $\ell^*$ with $m$ neurons, let $g_\ell(\vartheta;D)=\nabla_{\vartheta^\ell}\mathcal{L}(\vartheta;D)$ denote its aggregated layer gradient. The attacked-layer signal is
\begin{align}
\nabla^*_{\ell}
&=
\begin{cases}
\theta^\ell-\theta_u^\ell,
& \text{approx},\\
g_\ell(\theta;D_{\mathrm{forget}})-g_\ell(\theta_u;D_{\mathrm{forget}}),
& \text{exact}.
\end{cases}
\end{align}
We stack the neuron-wise weight-block signals as $G=[(\nabla^*_{w_1})^\top,\ldots,(\nabla^*_{w_m})^\top]^\top\in\mathbb{R}^{m\times d_\ell}$, where $d_\ell$ is the input-feature dimension of the selected layer.

\subsection{Signal separation}\label{sec:signal-separation}
The rows of $G$ mix contributions from all $n$ forgotten samples. We model this aggregation as a noisy BSS problem and recover one source feature per sample.

\subsubsection{Framing UIA as a BSS problem}\label{sec:framing_BSS}
We formulate the observed layer signal as a noisy linear mixture $G\approx\widetilde{A}X+N$, where the rows of $X$ are forgotten-sample features and the rows of $G$ are neuron-wise mixtures. In the ICA formulation, the $d_\ell$ feature coordinates provide the observations over which the statistics of the $n$ latent sources are estimated.

For any architecture containing the selected fully connected layer, let $x_j \in \mathbb{R}^{d_\ell}$ be the deep feature embedding of the $j$-th forgotten sample extracted right before the target fully connected layer $\ell^*$, with $x_j = \text{Enc}(x^{raw}_j)$. For a weight matrix $\theta^\ell \in \mathbb{R}^{m \times d_\ell}$, the pre-activation of neuron $i$ is $z_{ij} = \langle\theta_i^\ell, x_j\rangle$, where $\langle \cdot, \cdot \rangle$ denotes the inner product between the weight vector and the input feature. By the chain rule, the loss gradient with respect to neuron $i$'s weight vector for sample $x_j$ is:
\begin{align}
    \frac{\partial \mathcal{L}}{\partial \theta_i^\ell}\bigg|_{x_j}
    = \underbrace{\frac{\partial \mathcal{L}}{\partial z_{ij}}}_{\delta_{ij}
    \in \mathbb{R}} x_j^T
\end{align}
where $\delta_{ij}$ is the scalar error signal backpropagated from subsequent layers. For a forget set $D_{\text{forget}} = \{x^{\mathrm{raw}}_1, \ldots, x^{\mathrm{raw}}_n\}$ with corresponding embeddings $\{x_1, \ldots, x_n\}$, the aggregated gradient at neuron $i$ is therefore an exact linear combination of the input features:
\begin{align}
    \nabla_{\theta_i^\ell} \mathcal{L} = \sum_{j=1}^{n} \delta_{ij} x_j^T
\end{align}
where $\delta_{ij}$ are scalar mixing coefficients determined by the backpropagation signal. In matrix form across all $m$ neurons, this yields an aggregated gradient matrix $G_{\mathrm{grad}} = A \cdot X$ exactly, where $A_{ij} = \delta_{ij}$. Thus, the exact linear mixing property holds for a fixed-model aggregate gradient at the FC-layer boundary, regardless of the depth or non-linearity of the preceding feature extractor $\text{Enc}(\cdot)$.

For approximate checkpoint updates, the accumulated forget-set contribution forms the source-aligned term $\widetilde{A}X$, while activation drift, retain updates, optimizer state, weight decay, and stochasticity are absorbed into $N$. For the exact-oracle regime, the difference of the two batch gradients yields $(A_\theta-A_u)X_u+A_\theta(X_\theta-X_u)$, where the second term captures representation drift. Hence, both regimes motivate
\begin{align}
G\approx\widetilde{A}X+N,
\label{eq2}
\end{align}
where $G\in\mathbb{R}^{m\times d_\ell}$, $\widetilde{A}\in\mathbb{R}^{m\times n}$, $X\in\mathbb{R}^{n\times d_\ell}$, and $N\in\mathbb{R}^{m\times d_\ell}$. \rv{S-SURE centers $G$, whitens it to $n$ components, and learns a unit-row ICA unmixing matrix; with $W_{\mathrm{eff}}=W_{\mathrm{ICA}}W_{\mathrm{white}}$, restoring the removed mean yields $\hat X=W_{\mathrm{eff}}G$. The centering, whitening, and optimization details are provided in the extended version.}

Our objective is to find an effective unmixing operator $W_{\mathrm{eff}} \in \mathbb{R}^{n \times m}$ that inverts the mixing process to recover the source features:
\begin{align}
    \hat{X}=W_{\mathrm{eff}}G
    =W_{\mathrm{eff}}\widetilde{A}X+W_{\mathrm{eff}}N. \label{eq3}
\end{align}
ICA identifies the sources only up to permutation, sign, and scale. Ideally, $W_{\mathrm{eff}}\widetilde{A}\approx PD$ while $W_{\mathrm{eff}}N$ remains small, giving $\hat{X}\approx PDX$, where $P$ is a permutation matrix and $D$ captures scaling and sign.

This recovery requires the mixing matrix $\widetilde{A}$ to have full column rank and the sources to be statistically independent and non-Gaussian, with at most one Gaussian source. The corresponding dimensional conditions are $m\geq n$ and $\operatorname{rank}(G_c)\geq n$, the latter of which allows the whitening step to retain $n$ components.

\paragraph{Regularization for unlearning noise}
\rv{Let $\mathcal{L}_{\mathrm{ICA}}$ denote the standard ICA separation objective comprising contrast, decorrelation, and an input-space image prior where applicable, as detailed in the extended version.} We regularize the effective operator $W_{\mathrm{eff}}=W_{\mathrm{ICA}}W_{\mathrm{white}}$ to limit amplification of the residual in Equation~\ref{eq3}. The resulting objective is:
\begin{align}
\mathcal{L}_{\mathrm{total}}(W_{\mathrm{ICA}})
=
\mathcal{L}_{\mathrm{ICA}}(W_{\mathrm{ICA}})
+
\mathcal{R}_{\mathrm{noise}}(W_{\mathrm{ICA}})
\end{align}
where:
\begin{align}
\mathcal{R}_{\mathrm{noise}}(W_{\mathrm{ICA}})
=
\lambda_F\|W_{\mathrm{ICA}}W_{\mathrm{white}}\|_F^2
=\lambda_F\|W_{\mathrm{eff}}\|_F^2.
\end{align}
where $\lambda_F$ controls the regularization strength.

\paragraph{Noise-amplification bound} For any residual matrix $N$, submultiplicativity gives:
\begin{align}
\|W_{\mathrm{eff}}N\|_F
\leq \|W_{\mathrm{eff}}\|_F\|N\|_2.\label{eq:noise-amplification-bound}
\end{align}
Because $W_{\mathrm{eff}}$ maps both the signal term $W_{\mathrm{eff}}\widetilde{A}X$ and the residual $W_{\mathrm{eff}}N$ in Equation~\ref{eq3}, Equation~\ref{eq:noise-amplification-bound} is informative only when the penalty selects among unmixing operators that already preserve the signal (e.g., $W_{\mathrm{eff}}\widetilde{A}\approx PD$). The constraint fixes $W_{\mathrm{eff}}$ only along the $n$ signal-carrying directions; every other direction sees only noise, so the penalty drives it toward zero. Operating in this regime with small $\lambda_F$, the ICA contrast term fixes the separation, and the Frobenius term acts as a minimum-norm tie-breaker that lowers the residual-amplification ceiling without attenuating the signal. \rv{Table~\ref{tab:psnr_comparison_multibatch} shows PSNR gains consistent with empirical stabilization but does not isolate noise suppression.}

\subsection{Feature reconstruction}\label{sec:feature-reconstruction}
\rv{Signal separation returns the source estimate $\hat X$. Input-space FC sources require no further inversion, whereas hidden ConvNet, ResNet18, and ViT-B/16 features are mapped back to images by optimizing dummy inputs and labels against the recovered representations. The feature-inversion objective combines cosine representation matching, an auxiliary gradient-matching heuristic using the regime-specific attacked-layer signal, and total variation under the original model for Approx. or the retrained model for Exact+O. The attacker receives no forgotten labels; the full objective and optimization details are provided in the extended version.}

\section{Experiments and evaluation}\label{sec:experiment}

\subsection{Datasets and models}
\rv{We evaluate S-SURE on CIFAR10, CIFAR100 \cite{Krizhevsky2009LearningML}, STL10 \cite{pmlr-v15-coates11a}, and LFW \cite{article} using FC \cite{kariyappa2022cocktailpartyattackbreaking}, ConvNet \cite{hu2024learnwantunlearnunlearning}, ResNet18 \cite{7780459}, and an ImageNet-pretrained ViT-B/16 \cite{deng2009imagenet,dosovitskiy2020image}. S-SURE targets the first linear layer in each architecture. For ViT-B/16, this is the 256-unit hidden fully connected layer of its CLS-token MLP head. The attacked-layer width satisfies $m\geq n$ for all evaluated deletion batches, where $n\leq32$. Full architecture and training details are provided in the extended version.}

\subsection{Evaluation metrics}
We evaluate recovery at the image, feature, and semantic levels. Image quality is measured using MSE, PSNR \cite{4775883}, and LPIPS \cite{8578166}, while feature recovery uses cosine similarity, NMSE, and $R^2$. Semantic leakage is measured using Top-$k$ classification accuracy and feature-space Recall@$k$ for $k\in\{1,5\}$. Recall@$k$ is an evaluator-side diagnostic computed against the reference gallery and does not assume that S-SURE has access to that gallery. To account for ICA ambiguities, we match recovered and true components with the Hungarian algorithm using absolute cosine similarity for feature-space evaluation only and apply least-squares affine alignment when computing NMSE and $R^2$. \rv{For FC, recovered sources are min--max scaled to $[0,1]$ without ground truth, which is used only to select ICA polarity and perform Hungarian matching at evaluation under the same protocol for all baselines.} Hungarian matching is used only to score the unordered reconstruction set; S-SURE does not associate an output with \rv{a deletion record}.

\subsection{Experiment settings}
Approximate unlearning uses 20 gradient descent--ascent steps with a learning rate of $0.01$ and equal weights for forget-loss ascent and retain-loss descent. This representative configuration follows prior UIA practice \cite{hu2024learnwantunlearnunlearning}, and our approximate-regime claims are scoped accordingly. Exact unlearning \rv{retrains FC, ConvNet, and ResNet18 on retained data for 50 epochs at $10^{-3}$, while ViT-B/16 follows the extended-version AdamW protocol. We evaluate deletion batches of $n\in\{1,8,16,32\}$ over ten batches per setting using identical forget/retain splits across methods.} Source-separation, feature-inversion, and optimization hyperparameters are provided in the \rv{extended version}.

\subsection{Evaluation results}

\subsubsection{RQ1: Multi-sample recovery}


\begin{table*}[!t]
\centering
\small
\setlength{\tabcolsep}{2.5pt}
\renewcommand{\arraystretch}{1.04}
\begin{tabular}{@{}clccc@{\hspace{5pt}}clcccc@{}}
\toprule
& & \multicolumn{3}{c}{\textbf{Approx. \,|\, Exact+O}}
& & & \multicolumn{4}{c}{\textbf{Approx. \,|\, Exact+O}} \\
\cmidrule(lr){3-5} \cmidrule(lr){8-11}
\textbf{Algo} & \textbf{Data/$n$} & \textbf{FC} & \textbf{ConvNet} & \textbf{ResNet18}
& \textbf{Algo} & \textbf{Data/$n$} & \textbf{FC} & \textbf{ConvNet} & \textbf{ResNet18} & \rv{\textbf{ViT-B/16}} \\
\midrule
\multirow{9}{*}{Hu-UIA}
& C10/8    & 8.75\,|\,8.79   & 8.45\,|\,8.45   & 9.85\,|\,8.56
& \multirow{9}{*}{\shortstack{S-SURE\\w/o Frob.}}
& C10/8    & 13.53\,|\,13.75 & 11.86\,|\,10.83 & 9.86\,|\,9.23 & \rv{11.49\,|\,\textbf{11.07}} \\
& C10/16   & 8.63\,|\,7.70   & 7.42\,|\,6.98   & 9.44\,|\,8.12
& & C10/16   & 12.59\,|\,13.38 & 10.75\,|\,10.25 & 9.01\,|\,8.93 & \rv{11.42\,|\,11.09} \\
& C10/32   & 7.99\,|\,6.65   & 8.23\,|\,7.32   & 8.83\,|\,7.80
& & C10/32   & 11.04\,|\,11.45 & 10.93\,|\,10.23 & 8.67\,|\,8.57 & \rv{10.36\,|\,10.45} \\
\addlinespace[1.5pt]
& STL10/8  & 9.44\,|\,11.00  & 11.04\,|\,9.57  & 10.46\,|\,8.53
& & STL10/8  & 17.69\,|\,14.52 & 12.04\,|\,11.50 & 11.13\,|\,10.14 & \rv{11.49\,|\,11.43} \\
& STL10/16 & 9.93\,|\,10.57  & 10.09\,|\,7.50  & 10.07\,|\,8.24
& & STL10/16 & 13.37\,|\,14.77 & 11.29\,|\,11.04 & 10.34\,|\,9.58 & \rv{11.43\,|\,11.41} \\
& STL10/32 & 8.99\,|\,7.63   & 7.64\,|\,7.65   & 8.67\,|\,8.54
& & STL10/32 & 14.13\,|\,12.66 & 11.19\,|\,10.65 & 10.28\,|\,9.47 & \rv{11.46\,|\,\textbf{11.40}} \\
\addlinespace[1.5pt]
& C100/8   & 11.27\,|\,10.38 & 8.03\,|\,7.17   & 9.27\,|\,8.99
& & C100/8   & 13.02\,|\,11.24 & 10.50\,|\,9.52  & 10.38\,|\,9.74 & \rv{12.13\,|\,10.48} \\
& C100/16  & 10.36\,|\,9.73  & 8.52\,|\,6.39   & 8.52\,|\,8.93
& & C100/16  & 11.94\,|\,11.13 & 10.35\,|\,9.35  & 10.19\,|\,9.57 & \rv{11.86\,|\,10.56} \\
& C100/32  & 10.33\,|\,9.05  & 8.34\,|\,7.23   & 7.72\,|\,8.59
& & C100/32  & 11.13\,|\,10.34 & 8.59\,|\,8.97   & 9.89\,|\,8.21 & \rv{11.69\,|\,\textbf{10.21}} \\
\midrule
\multirow{9}{*}{HRec}
& C10/8    & 9.65\,|\,8.57   & 8.10\,|\,8.80   & 8.99\,|\,7.71
& \multirow{12}{*}{S-SURE}
& C10/8    & \textbf{20.25\,|\,18.74} & \textbf{13.08\,|\,13.73} & \textbf{10.79\,|\,9.91} & \rv{\textbf{12.41}\,|\,11.04} \\
& C10/16   & 7.61\,|\,6.98   & 8.45\,|\,8.60   & 8.22\,|\,7.66
& & C10/16   & \textbf{17.52\,|\,16.84} & \textbf{11.23\,|\,11.87} & \textbf{10.65\,|\,9.75} & \textbf{\rv{11.48\,|\,11.10}} \\
& C10/32   & 6.57\,|\,6.30   & 8.17\,|\,8.64   & 8.18\,|\,7.59
& & C10/32   & \textbf{14.70\,|\,14.64} & \textbf{10.99\,|\,10.68} & \textbf{9.33\,|\,9.28} & \textbf{\rv{10.54\,|\,10.53}} \\
\addlinespace[1.5pt]
& STL10/8  & 9.28\,|\,8.94   & 10.36\,|\,9.30  & 9.64\,|\,9.14
& & STL10/8  & \textbf{20.54\,|\,21.07} & \textbf{14.69\,|\,12.71} & \textbf{11.70\,|\,10.35} & \textbf{\rv{11.66\,|\,11.48}} \\
& STL10/16 & 8.57\,|\,8.02   & 10.46\,|\,9.06  & 9.24\,|\,9.05
& & STL10/16 & \textbf{19.13\,|\,18.59} & \textbf{12.42\,|\,11.45} & \textbf{10.72\,|\,10.31} & \textbf{\rv{11.82\,|\,11.44}} \\
& STL10/32 & 8.32\,|\,7.81   & 10.60\,|\,9.91  & 9.07\,|\,8.53
& & STL10/32 & \textbf{17.48\,|\,17.27} & \textbf{11.51\,|\,11.36} & \textbf{10.37\,|\,9.79} & \textbf{\rv{11.66\,|\,11.40}} \\
\addlinespace[1.5pt]
& C100/8   & 6.99\,|\,7.50   & 10.59\,|\,8.29  & 9.54\,|\,8.86
& & C100/8   & \textbf{14.47\,|\,12.78} & \textbf{11.61\,|\,11.09} & \textbf{10.55\,|\,10.53} & \textbf{\rv{12.66\,|\,11.22}} \\
& C100/16  & 6.95\,|\,7.34   & 10.17\,|\,7.84  & 9.49\,|\,8.83
& & C100/16  & \textbf{13.05\,|\,11.15} & \textbf{10.88\,|\,10.75} & \textbf{10.43\,|\,9.66} & \textbf{\rv{12.13\,|\,10.65}} \\
& C100/32  & 6.33\,|\,7.31   & 9.48\,|\,7.67   & 9.15\,|\,8.66
& & C100/32  & \textbf{12.58\,|\,10.83} & \textbf{10.71\,|\,10.52} & \textbf{10.00\,|\,9.53} & \textbf{\rv{12.04\,|\,10.21}} \\
\addlinespace[1.5pt]
\multicolumn{5}{c}{\multirow{3}{*}{\textit{\textbf{Baselines not evaluated on LFW}}}} & & \rv{LFW/8}  & \rv{15.10\,|\,14.74} & \rv{13.90\,|\,12.93} & \rv{10.95\,|\,11.14} & \rv{10.56\,|\,10.45} \\
\multicolumn{5}{c}{} & & \rv{LFW/16} & \rv{13.52\,|\,12.72} & \rv{12.27\,|\,12.22} & \rv{10.44\,|\,10.08} & \rv{10.56\,|\,10.44} \\
\multicolumn{5}{c}{} & & \rv{LFW/32} & \rv{12.05\,|\,11.60} & \rv{11.42\,|\,11.53} & \rv{9.63\,|\,9.35}   & \rv{10.47\,|\,9.63} \\
\bottomrule
\end{tabular}
\caption{Mean PSNR (dB) across deletion-batch sizes. C10 and C100 denote CIFAR10 and CIFAR100, respectively. Each cell reports Approx. \,|\, Exact+O. HRec is applied to the same regime-specific attacked-layer signal as a cross-setting reference. The left panel contains prior baselines; w/o Frob. denotes the unregularized S-SURE ablation. Higher is better, and \rv{best available values within each model and configuration} are in \textbf{bold}.}
\label{tab:psnr_comparison_multibatch}
\end{table*}

\rv{Table~\ref{tab:psnr_comparison_multibatch} shows that S-SURE attains the highest PSNR in every evaluated CIFAR10/CIFAR100/STL10 baseline-comparison configuration, including deletion batches of 32 samples, and reports additional S-SURE results on ViT-B/16 and LFW.} To summarize its advantage, we compute the relative improvement over the stronger of Hu-UIA and HRec for each configuration and average the resulting percentages over the nine configurations. The average gain is largest for FC, at approximately $75$--$78\%$, and narrows to $10$--$15\%$ for ResNet18, with ConvNet falling between the two. This pattern is consistent with the additional difficulty of feature inversion in deeper architectures, whereas FC layers operate directly in the input space. \rv{For ViT-B/16, PSNR ranges from $10.47$ to $12.66$ dB under Approx. and from $9.63$ to $11.48$ dB under Exact+O. On LFW, fidelity decreases with batch size and remains limited on ResNet18 and ViT-B/16. Across the baseline comparison, ConvNet achieves approximately $10.5$--$14.7$ dB and ResNet18 achieves $9.3$--$11.7$ dB. These results indicate source-wise recovery and record linkability, but not uniformly high pixel fidelity.}

\begin{table}[t]
\centering
\small
\setlength{\tabcolsep}{2.5pt}
\begin{tabular}{@{}llccc@{}}
\toprule
\rv{\textbf{Method}} & \rv{\textbf{Model}} & \rv{$\boldsymbol{n=8}$} & \rv{$\boldsymbol{n=16}$} & \rv{$\boldsymbol{n=32}$} \\
\midrule
\multicolumn{5}{c}{\rv{\textbf{MSE} $\downarrow$ (lower is better)}} \\
\cmidrule(l{1.5em}r{1.5em}){1-5}
\multirow{3}{*}{\rv{S-SURE}}
& \rv{FC}       & \rv{0.027\,|\,0.038} & \rv{0.037\,|\,0.046} & \rv{0.044\,|\,0.053} \\
& \rv{ConvNet}  & \rv{0.066\,|\,0.066} & \rv{0.079\,|\,0.082} & \rv{0.085\,|\,0.087} \\
& \rv{ResNet18} & \rv{0.088\,|\,0.103} & \rv{0.092\,|\,0.109} & \rv{0.111\,|\,0.122} \\
\midrule
\multicolumn{5}{c}{\rv{\textbf{LPIPS} $\downarrow$ (lower is better)}} \\
\cmidrule(l{1.5em}r{1.5em}){1-5}
\multirow{3}{*}{\rv{Hu-UIA}}
& \rv{FC}       & \rv{0.467\,|\,0.559} & \rv{0.426\,|\,0.511} & \rv{0.523\,|\,0.660} \\
& \rv{ConvNet}  & \rv{0.468\,|\,0.410} & \rv{0.457\,|\,0.597} & \rv{0.580\,|\,0.576} \\
& \rv{ResNet18} & \rv{\textbf{0.400}\,|\,0.433} & \rv{\textbf{0.368}\,|\,0.418} & \rv{\textbf{0.360}\,|\,0.428} \\
\addlinespace
\multirow{3}{*}{\rv{HRec}}
& \rv{FC}       & \rv{0.380\,|\,0.429} & \rv{0.381\,|\,0.362} & \rv{0.365\,|\,0.388} \\
& \rv{ConvNet}  & \rv{0.453\,|\,0.424} & \rv{0.426\,|\,0.379} & \rv{0.395\,|\,0.417} \\
& \rv{ResNet18} & \rv{0.435\,|\,0.485} & \rv{0.397\,|\,0.481} & \rv{0.495\,|\,0.502} \\
\addlinespace
\multirow{3}{*}{\rv{S-SURE}}
& \rv{FC}       & \rv{\textbf{0.068}\,|\,\textbf{0.101}} & \rv{\textbf{0.086}\,|\,\textbf{0.104}} & \rv{\textbf{0.101}\,|\,\textbf{0.117}} \\
& \rv{ConvNet}  & \rv{\textbf{0.289}\,|\,\textbf{0.316}} & \rv{\textbf{0.315}\,|\,\textbf{0.342}} & \rv{\textbf{0.379}\,|\,\textbf{0.364}} \\
& \rv{ResNet18} & \rv{0.582\,|\,\textbf{0.344}} & \rv{0.571\,|\,\textbf{0.378}} & \rv{0.398\,|\,\textbf{0.350}} \\
\bottomrule
\end{tabular}
\caption{\rv{Macro-averaged MSE and LPIPS across C10, C100, and STL10. Each cell reports Approx.\,|\,Exact+O.}}
\label{tab:compact-mse-lpips}
\end{table}

Table~\ref{tab:compact-mse-lpips} shows that reconstruction error generally increases with deletion-batch size, while LPIPS is non-monotonic for ResNet18. \rv{S-SURE achieves lower LPIPS than the strongest baseline in 15 of 18 configurations, showing an overall perceptual-fidelity advantage across the evaluated settings.} For example, FC MSE under Approx. rises from $0.027$ at $n=8$ to $0.044$ at $n=32$. Together with Table~\ref{tab:psnr_comparison_multibatch}, these results indicate that inversion difficulty depends on the architecture, metric, and leakage regime.

\subsubsection{RQ2: Noise regularization}


\begin{figure}[ht]
    \centering
    \rv{\includegraphics[width=\linewidth]{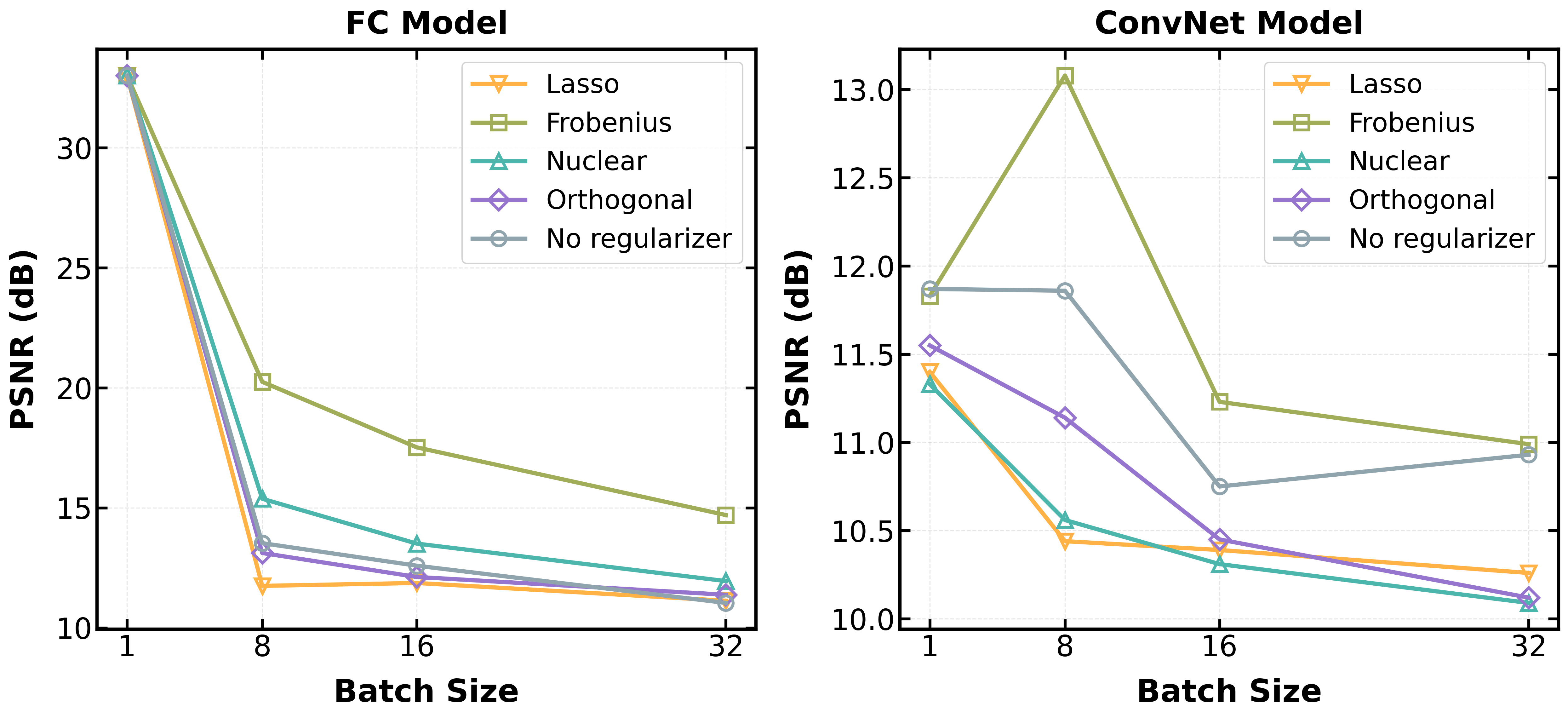}}
\caption{\rv{Mean CIFAR10 PSNR under Approx. with Frobenius, Lasso, Nuclear, Orthogonal, and no regularization \cite{tikhonov1963,tibshirani1996,recht2010,hyvarinen2001}.}}
    \label{fig:cifar10-compare-regularizer-approx}
\end{figure}

\rv{Figure~\ref{fig:cifar10-compare-regularizer-approx} shows that Frobenius regularization improves PSNR over no regularization by $6.72$, $1.22$, and $0.93$ dB for FC, ConvNet, and ResNet18 at $n=8$, respectively, but is not universally optimal across the settings. These results indicate that Frobenius serves as an empirical stabilizer, with smaller gains for deeper models.}

\begin{figure}[t]
    \centering
    \subfloat[\rv{ConvNet}]{\includegraphics[width=0.49\linewidth]{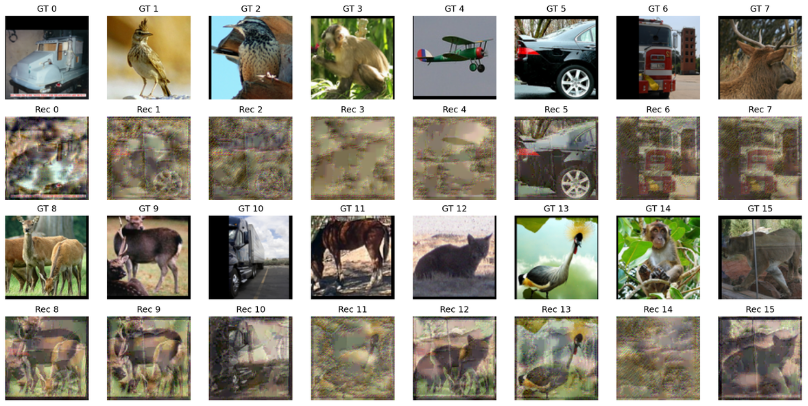}}
    \hfill
    \subfloat[\rv{ResNet18}]{\includegraphics[width=0.49\linewidth]{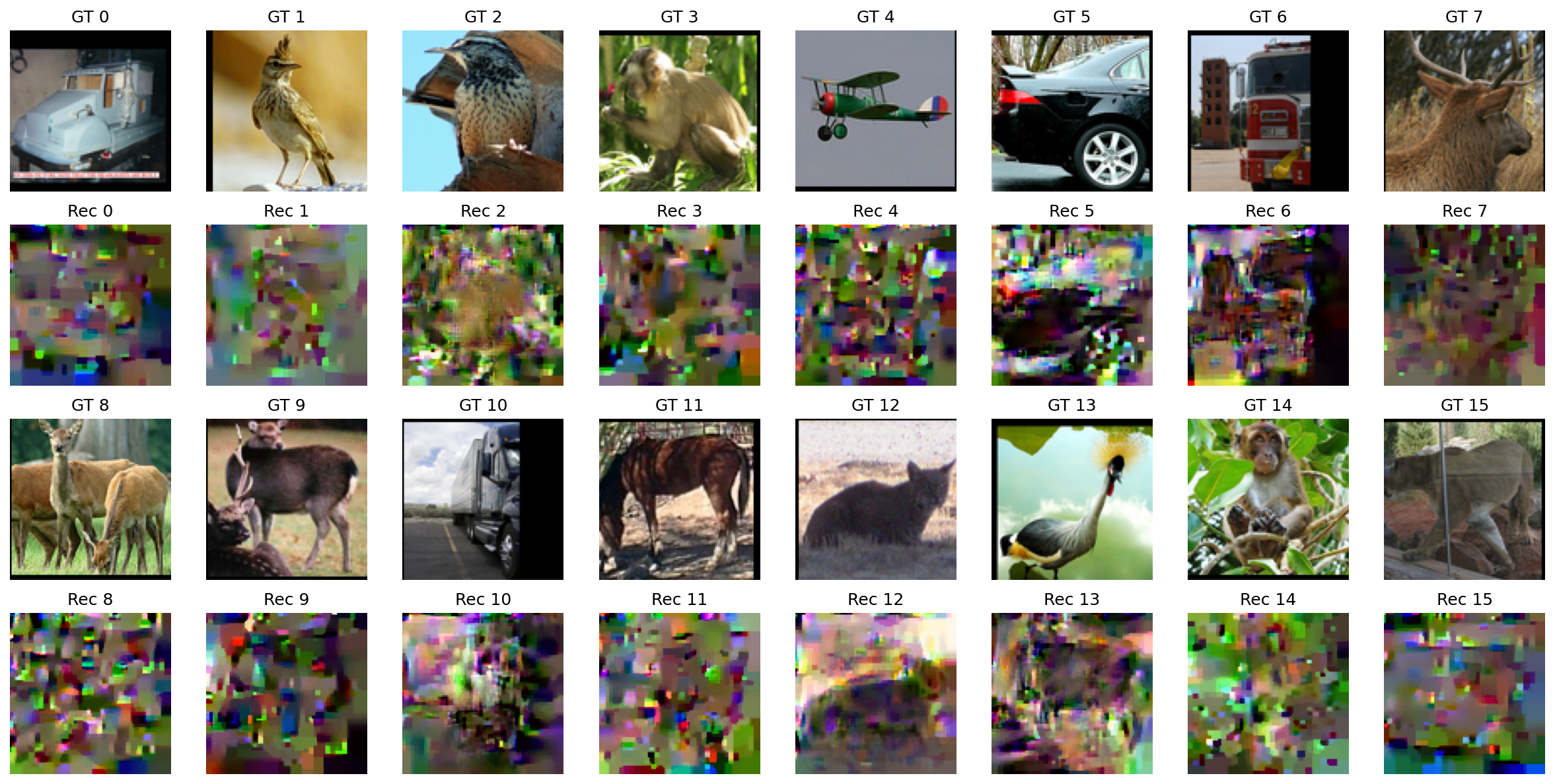}}
    \caption{\rv{Representative STL10 reconstructions for ConvNet and ResNet18 at $n=16$ under Exact+O.}}
    \label{fig:deeper-reconstructions}
\end{figure}

\subsubsection{RQ3: Leakage and practical assumptions}

\paragraph{Feature and semantic leakage}
\begin{table}[!t]
\centering
\small
\setlength{\tabcolsep}{2.5pt}
\begin{tabular}{llcc}
\toprule
\multicolumn{2}{l}{\textbf{Feature recovery}} & \textbf{Approx.} & \textbf{Exact+O} \\
\midrule
\multirow{6}{*}{\textbf{Cos.$\uparrow$}}
& C10/8    & $0.457\pm0.246$ & $0.455\pm0.373$ \\
& C10/32   & $0.306\pm0.136$ & $0.310\pm0.175$ \\
& C100/8   & $0.469\pm0.185$ & $0.440\pm0.255$ \\
& C100/32  & $0.295\pm0.125$ & $0.290\pm0.132$ \\
& STL10/8  & $0.499\pm0.262$ & $0.499\pm0.375$ \\
& STL10/32 & $0.320\pm0.145$ & $0.333\pm0.198$ \\
\midrule
\multicolumn{2}{l}{\textbf{Semantic leakage}} & \textbf{R@1 A/E} & \textbf{R@5 A/E} \\
\midrule
\multirow{6}{*}{\textbf{Recall$\uparrow$}}
& C10/8    & 45.00/51.25 & 61.25/61.25 \\
& C10/32   & 25.00/36.88 & 40.94/51.56 \\
& C100/8   & 55.00/50.00 & 75.00/70.00 \\
& C100/32  & 14.69/28.75 & 28.13/46.88 \\
& STL10/8  & 61.25/56.25 & 76.25/66.25 \\
& STL10/32 & 41.88/38.13 & 55.63/56.56 \\
\bottomrule
\end{tabular}
\caption{\rv{ConvNet feature cosine similarity (mean $\pm$ standard deviation) and record-linkage recall (\%) over ten deletion batches in the Approx./Exact+O regimes.}}
\label{tab:feature-semantic-leakage}
\end{table}

Table~\ref{tab:feature-semantic-leakage} shows that feature and record-linkage leakage persists across all evaluated datasets and leakage regimes. Mean cosine similarity decreases from $0.440$--$0.499$ at $n=8$ to $0.290$--$0.333$ at $n=32$. Even at $n=32$, STL10 R@1 remains $41.88\%$ under Approx. and $38.13\%$ under the exact-oracle regime. \rv{For ResNet18 on STL10 under Approx., R@1 decreases from $40.00\%$ at $n=8$ to $19.06\%$ at $n=32$, while the corresponding gallery-chance rates are $1.25\%$ and $0.31\%$.} These results indicate that larger deletion batches make source separation and record linkage more difficult, but do not eliminate feature-level leakage even when pixel fidelity is limited.

\begin{table}[!t]
\centering
\small
\subfloat[\label{tab:count-estimation-main}]{%
\setlength{\tabcolsep}{1pt}
\begin{tabular}{@{}ccccc@{}}
\toprule
& \multicolumn{2}{c}{\rv{Approx.}} & \multicolumn{2}{c}{\rv{Exact+O}} \\
\cmidrule(lr){2-3}\cmidrule(lr){4-5}
\rv{$n$} & \rv{$\hat n$} & \rv{MAE} & \rv{$\hat n$} & \rv{MAE} \\
\midrule
\rv{8}  & \rv{$11.8\pm1.5$} & \rv{$3.8$} & \rv{$7.6\pm0.5$}  & \rv{$0.4$} \\
\rv{16} & \rv{$19.0\pm1.6$} & \rv{$3.0$} & \rv{$14.2\pm0.9$} & \rv{$1.8$} \\
\rv{32} & \rv{$26.1\pm0.3$} & \rv{$5.9$} & \rv{$28.4\pm1.4$} & \rv{$3.6$} \\
\bottomrule
\end{tabular}
}
\par
\subfloat[\label{tab:count-misspecification-main}]{%
\setlength{\tabcolsep}{3pt}
\begin{tabular}{@{}rrrrr@{}}
\toprule
\rv{$n$} & \rv{$\hat n$} & \rv{Coverage} & \rv{Prec. UB} & \rv{Cosine} \\
\midrule
\rv{8}  & \rv{6}  & \rv{0.750} & \rv{1.000} & \rv{0.527} \\
\rv{8}  & \rv{7}  & \rv{0.875} & \rv{1.000} & \rv{0.509} \\
\rv{8}  & \rv{8}  & \rv{1.000} & \rv{1.000} & \rv{0.480} \\
\rv{8}  & \rv{9}  & \rv{1.000} & \rv{0.889} & \rv{0.508} \\
\rv{8}  & \rv{10} & \rv{1.000} & \rv{0.800} & \rv{0.530} \\
\rv{32} & \rv{24} & \rv{0.750} & \rv{1.000} & \rv{0.351} \\
\rv{32} & \rv{28} & \rv{0.875} & \rv{1.000} & \rv{0.334} \\
\rv{32} & \rv{32} & \rv{1.000} & \rv{1.000} & \rv{0.317} \\
\rv{32} & \rv{36} & \rv{1.000} & \rv{0.889} & \rv{0.331} \\
\rv{32} & \rv{40} & \rv{1.000} & \rv{0.800} & \rv{0.343} \\
\bottomrule
\end{tabular}
}
\caption{\rv{Deletion-count diagnostics showing (a) rank estimates and mean absolute errors over ten CIFAR10/ConvNet batches and (b) coverage, precision upper bound, and matched source cosine over 400 misspecified-count runs on CIFAR10 and STL10 in both regimes.}}
\label{tab:count-robustness-main}
\end{table}

\paragraph{\rv{Deletion-count robustness}}

\rv{Table~\ref{tab:count-estimation-main} shows that the numerical-rank proxy estimates $n$ with MAE $3.0$--$5.9$ under Approx. and $0.4$--$3.6$ under Exact+O when deletion-count metadata are unavailable. Table~\ref{tab:count-misspecification-main} shows that count misspecification produces a coverage--precision trade-off, while matched recovery cosine changes gradually. Underestimation limits coverage to $\hat n/n$, whereas overestimation preserves coverage but limits precision to $n/\hat n$. These results indicate that an incorrect count reduces coverage or precision rather than causing complete attack failure.}

\begin{table}[!t]
\centering
\small
\setlength{\tabcolsep}{2pt}
\begin{tabular}{lcc}
\hline
\textbf{Forget request} & \textbf{Source Pearson} & \textbf{Recovery cosine} \\
\hline
Random             & $0.197$ & $0.940 \pm 0.010$ \\
Same-class         & $0.172$ & $0.920 \pm 0.018$ \\
Highly correlated  & $0.742$ & $0.862 \pm 0.049$ \\
\rv{Non-IID (Dirichlet $\alpha=0.1$)} & \rv{$0.189$} & \rv{$0.781 \pm 0.074$} \\
\rv{Class-imbalanced (10:1)} & \rv{$0.204$} & \rv{$0.652 \pm 0.074$} \\
\rv{Class-level proxy} & \rv{$0.145$} & \rv{$0.764 \pm 0.073$} \\
\hline
\end{tabular}
\caption{\rv{FC recovery under six distribution settings on CIFAR10. Recovery cosine is reported as mean $\pm$ standard deviation over ten batches of 8 samples.}}
\label{tab:correlated_forget}
\end{table}

\paragraph{Robustness to correlated deletion requests}

Table~\ref{tab:correlated_forget} shows that stronger source correlation reduces recovery quality. Under highly correlated requests, source Pearson reaches $0.742$ while recovery cosine remains $0.862$. \rv{Under the additional distribution shifts, recovery cosine is $0.781$ for non-IID batches, $0.652$ for the class-imbalanced stream, and $0.764$ for the class-level proxy. These results indicate that source dependence and distribution shift make separation difficult without eliminating feature leakage.}

\section{Limitations \& defenses}\label{sec:discussion-limitation}

\paragraph{Limitations} \rv{S-SURE requires a selected layer with an exploitable linear mixing structure. The approximate regime assumes white-box access to both checkpoints, whereas the exact-oracle regime assumes the release of a one-time aggregated gradient difference. Recovery may degrade when forgotten representations violate the ICA source assumptions.}

\paragraph{Defenses} \rv{For approximate checkpoint access, checkpoint retirement or access controls that prevent simultaneous access to both model versions eliminate the observation channel. Coarsening, clipping, or parameter-space noise may further reduce leakage. For exact-oracle access, the primary defense is to avoid releasing aggregate gradients over the hidden forget batch or restrict audit-interface access.}

\section{Conclusion}\label{sec:conclusion}
We present S-SURE, a multi-sample unlearning inversion attack that models the leakage signals as noisy BSS and uses Frobenius-regularized ICA to recover per-sample features. Across datasets and architectures, S-SURE outperforms the evaluated baselines under the approximate and exact-oracle regimes for deletion batches up to $32$. Moreover, feature-level results reveal measurable leakage before image inversion, while semantic results show record linkability when pixel fidelity is limited. Exact-oracle depends on a one-time aggregated-gradient oracle and does not imply direct inversion from independently retrained checkpoints. Overall, these results motivate leakage-aware interfaces and defenses.

\section*{\rv{Acknowledgments}}
\rv{This research was supported by The VNUHCM-University of Information Technology's Scientific Research Support Fund.}

\bibliography{aaai2027}
\FloatBarrier
\clearpage
\appendix
\def\SSUREAppendixIncluded{1}%
\ifdefined\SSUREAppendixIncluded
\def\SSUREAppendixFooter{}
\else
\pdfminorversion=5
\documentclass[letterpaper]{article} 
\usepackage{aaai2027}  
\usepackage[hyphens]{url}  
\usepackage{graphicx} 
\urlstyle{rm} 
\def\UrlFont{\rm}  
\usepackage{natbib}  
\usepackage{caption} 
\frenchspacing  

%
\usepackage{booktabs}
\usepackage{amsmath}
\usepackage{amssymb}
\usepackage{multirow}
\usepackage{subfig}
\newcommand{\rv}[1]{\textcolor{black}{#1}}

%
\pdfinfo{
/TemplateVersion (2027.1)
}

\setcounter{secnumdepth}{2} 

%


\title{\rv{Supplementary Material for S-SURE: Recovering Multiple Forgotten Samples from Noisy Machine Unlearning}}
\author{
Hoang-Trung Le-Pham\textsuperscript{\rm 1,2},
Kim-Hung Le\textsuperscript{\rm 1,2}\corresponding
}
\affiliations{
\textsuperscript{\rm 1}University of Information Technology, Ho Chi Minh City, Vietnam\\
\textsuperscript{\rm 2}Vietnam National University, Ho Chi Minh City, Viet Nam
}

\begin{document}

\maketitle
\def\SSUREAppendixFooter{\bibliography{aaai2027}\end{document}}
\fi

\makeatletter
\setlength{\@fptop}{0pt}
\setlength{\@fpsep}{8pt plus 1pt minus 1pt}
\setlength{\@fpbot}{0pt plus 1fil}
\setlength{\@dblfptop}{0pt}
\setlength{\@dblfpsep}{8pt plus 1pt minus 1pt}
\setlength{\@dblfpbot}{0pt plus 1fil}
\makeatother
\renewcommand{\topfraction}{0.95}
\renewcommand{\bottomfraction}{0.90}
\renewcommand{\textfraction}{0.05}
\renewcommand{\floatpagefraction}{0.80}
\renewcommand{\dbltopfraction}{0.95}
\renewcommand{\dblfloatpagefraction}{0.80}
\setcounter{topnumber}{5}
\setcounter{bottomnumber}{3}
\setcounter{totalnumber}{8}
\setcounter{dbltopnumber}{3}
\raggedbottom

\section{Additional methodological details}
\rv{This section expands the regime-specific observation model and ICA objective used in the main paper. We first derive the noisy linear mixture in each leakage regime and then state the complete separation objective.}

\subsection{Regime-specific linear-mixture derivations}
For the evaluated GDA procedure, let $g_t=\nabla\mathcal{L}_{\mathrm{retain}}(\theta_t)-\nabla\mathcal{L}_{\mathrm{forget}}(\theta_t)$ and $c_t=\min\{1,1/\lVert g_t\rVert_2\}$. We use global gradient-norm clipping at $1.0$, so $\theta_{t+1}=\theta_t-\eta_t c_t g_t$, and the observed checkpoint signal is $\nabla^*=\theta_0-\theta_T$. Let $x_j=x_j^{(0)}$ denote the original-model embedding. Grouping the forget contribution across the $T$ steps gives
\begin{align}
\nabla^*_{w_i}
&=\sum_{j=1}^{n}\widetilde{A}_{ij}x_j^T
+N_i^{\mathrm{drift}}+R_i, \nonumber\\
\widetilde{A}_{ij}
&=-\sum_{t=0}^{T-1}\eta_t c_t\delta_{ij}^{(t)}.
\end{align}
Here, $N_i^{\mathrm{drift}}=-\sum_{j=1}^{n}\sum_{t=0}^{T-1}\eta_t c_t\delta_{ij}^{(t)}(x_j^{(t)}-x_j)^T$ captures activation drift, while $R_i$ collects the clipped retain-set contribution and stochastic effects. Both terms are absorbed into the residual matrix $N$.

\rv{The exact-oracle regime yields the same mixture form through a different observation channel.} Let $A_\theta,X_\theta$ and $A_u,X_u$ denote the mixing coefficients and features at the original and retrained models, respectively. Taking $X=X_u$ yields
\begin{align}
G_{\mathrm{oracle}}
&=A_\theta X_\theta-A_uX_u \nonumber\\
&=(A_\theta-A_u)X_u+A_\theta(X_\theta-X_u) \nonumber\\
&=\widetilde{A}X+N^{\mathrm{drift}},
\end{align}
where $\widetilde{A}=A_\theta-A_u$ and $N^{\mathrm{drift}}=A_\theta(X_\theta-X_u)$. Thus, the recovered source matrix lies in the retrained model's representation space. Together, the two derivations motivate $G\approx\widetilde{A}X+N$.

\subsection{Detailed ICA objective}
\rv{Having established the common noisy-mixture form, we next specify the separation objective.} Given the observed matrix $G$, we center and whiten it while retaining $n$ components:
\begin{align}
G_c &= G-\mu_G\mathbf{1}^{T}, &
G_w &= W_{\mathrm{white}}G_c,
\end{align}
where $\mu_G\in\mathbb{R}^{m\times 1}$ contains the row means. ICA learns a unit-row unmixing matrix $W_{\mathrm{ICA}}$ from $G_w$, giving $\hat X_c=W_{\mathrm{ICA}}G_w$. Restoring the removed mean gives
\begin{align}
\hat X
&=\hat X_c+W_{\mathrm{ICA}}W_{\mathrm{white}}\mu_G\mathbf{1}^{T}
=W_{\mathrm{eff}}G, \\
W_{\mathrm{eff}}&=W_{\mathrm{ICA}}W_{\mathrm{white}}
\in\mathbb{R}^{n\times m}.
\end{align}

For centered separated component $\hat{x}_{c,j}\in\mathbb{R}^{d_\ell}$, the log-cosh contrast surrogate averages over its feature coordinates:
\begin{align}
J(\hat{x}_{c,j})=\left[\frac{1}{d_\ell}\sum_{k=1}^{d_\ell}\frac{1}{a}\log\cosh(a\hat{x}_{c,jk})\right]^2,
\end{align}
where $a=1$ in all reported experiments. For numerical stability, the implementation clips $a\hat{x}_{c,jk}$ to $[-10,10]$ before evaluating $\log\cosh$. We optimize $W_{\mathrm{ICA}}\in\mathbb{R}^{n\times n}$ under $\|w_i\|_2=1$ for every row. The decorrelation penalty is
\begin{align}
\mathcal{R}_{\mathrm{decor}}
=\operatorname{mean}\!\left[
\exp\!\left(\tau\left|W_{\mathrm{ICA}}W_{\mathrm{ICA}}^T\right|\right)-1
\right].
\end{align}
Here, $\tau>0$ is the decorrelation temperature. The mean is taken over the full pairwise cosine matrix $|W_{\mathrm{ICA}}W_{\mathrm{ICA}}^T|$. Its diagonal entries contribute an optimization-independent constant because every row has unit norm. This penalty discourages redundant directions but does not guarantee mutual independence. When separation is performed directly in image space for FC, we use the total-variation prior
\begin{align}
\mathcal R_P(\hat X)
&=\operatorname{mean}_{j,c,h,w}\!\left|\hat X_{j,c,h,w+1}-\hat X_{j,c,h,w}\right| \nonumber\\
&\quad+\operatorname{mean}_{j,c,h,w}\!\left|\hat X_{j,c,h+1,w}-\hat X_{j,c,h,w}\right|.
\end{align}
Here, each recovered row is reshaped to the image dimensions before evaluating the penalty. In the implementation, \(\lambda_{P,\mathrm{ICA}}\) corresponds to the CLI argument \texttt{--tv}. All reported input-space experiments use \texttt{--tv=0.1}. The implementation also exposes optional negative-value and elementwise \(\ell_1\) penalties through \texttt{--nv} and \texttt{--l1}, respectively, but both are set to zero in the reported experiments and are not part of \(\mathcal R_P\) evaluated here. For feature-space separation, \(\mathcal R_P=0\) in the reported experiments. Let $W_{\mathrm{eff}}=W_{\mathrm{ICA}}W_{\mathrm{white}}$. The resulting loss is
\begin{align}
\mathcal L_{\mathrm{total}}
&=-\mathbb E_j[J(\hat{x}_{c,j})]
+\lambda_{\mathrm{decor}}\mathcal R_{\mathrm{decor}}
+\lambda_{P,\mathrm{ICA}}\mathcal R_P \nonumber\\
&\quad+\lambda_F\|W_{\mathrm{eff}}\|_F^2.
\end{align}
After each Adam update $\Delta_t$, we set $W_{\mathrm{ICA}}^{(t+1)}=\operatorname{RowNorm}(W_{\mathrm{ICA}}^{(t)}+\Delta_t)$. For every residual matrix $N$,
\begin{align}
\|W_{\mathrm{eff}}N\|_F\leq\|W_{\mathrm{eff}}\|_F\|N\|_2.
\end{align}
If $W_{\mathrm{eff}}$ is fixed independently of a zero-mean perturbation whose $d_\ell$ columns have common covariance $\Sigma_N$, then
\begin{align}
\mathbb E\|W_{\mathrm{eff}}N\|_F^2
&=d_\ell\operatorname{tr}(W_{\mathrm{eff}}\Sigma_NW_{\mathrm{eff}}^T) \nonumber\\
&\leq d_\ell\|\Sigma_N\|_2\|W_{\mathrm{eff}}\|_F^2.
\end{align}
The first inequality is deterministic and applies to the observed residual. The expectation statement requires the stated independence condition. In the signal-preserving regime considered in the main paper, the ICA contrast fixes the separation and a small $\lambda_F$ makes the Frobenius term a minimum-norm tie-breaker among signal-preserving operators. It therefore lowers the residual-amplification ceiling without attenuating the recovered signal. \rv{Section~\ref{sec:supp-frobenius-statistics} evaluates this role empirically rather than assuming that the penalty improves every setting uniformly.}

\section{Reproducibility details}
\rv{This section records the model, unlearning, attack, and evaluation settings used throughout the experiments.}

\subsection{Models, data, and unlearning}\label{sec:supp-models-data-unlearning}
The original FC, ConvNet, and ResNet18 models are trained for $50$ epochs with Adam, learning rate $10^{-3}$, and batch size $128$. FC has a $d_{\ell}\!\rightarrow\!256\!\rightarrow\!C$ classifier. ConvNet applies one $64$-channel convolution and max pooling before a $16{,}384\!\rightarrow\!256\!\rightarrow\!128\!\rightarrow\!C$ classifier on CIFAR10/CIFAR100. The corresponding first-linear input dimension is $147{,}456$ on STL10. ResNet18 replaces average pooling by flattening and uses a $d_{\ell}\!\rightarrow\!512\!\rightarrow\!C$ head, where $d_{\ell}=8192$ on CIFAR10/CIFAR100 and $d_{\ell}=4608$ on STL10. The attacked layers are the first linear layers of these heads, with output widths $256$, $256$, and $512$, respectively.

\rv{The additional experiments extend the evaluation to LFW \cite{article} using FC, ConvNet, ResNet18, and an ImageNet-pretrained ViT-B/16 \cite{deng2009imagenet,dosovitskiy2020image}. LFW uses a deterministic $80/20$ within-identity split with seed $42$. Images are resized to $96\times96$, augmented with random resized crops and horizontal flips during training, and normalized using the ImageNet mean and standard deviation.}

\rv{For ViT-B/16, the evaluation covers CIFAR10, CIFAR100, STL10, and LFW. The backbone bilinearly resizes inputs to $224\times224$, and the CLS-token MLP head has dimensions $768\!\rightarrow\!256\!\rightarrow\!C$ with a Tanh activation. We attack its 256-unit hidden fully connected layer. The pretrained backbone and MLP head are jointly trained with AdamW, learning rate $10^{-4}$, weight decay $0.05$, batch size $32$, and a cosine schedule for at most $30$ epochs with early stopping. ViT-B/16 uses $20{,}000$ ICA iterations with learning rate $0.01$, $\lambda_{\rm decor}=5$, and $\tau=7.5$, followed by feature inversion with learning rate $0.1$. These experiments evaluate both leakage regimes with $n\in\{8,16,32\}$.}

\rv{Approximate unlearning applies $20$ equal-weight gradient descent--ascent steps with learning rate $0.01$. Ascent uses the forget loss, descent uses the retain loss, and the combined full-model direction is globally clipped to norm $1.0$ at every step. By contrast, Exact+O independently retrains FC, ConvNet, and ResNet18 on the retained set for $50$ epochs with Adam, learning rate $10^{-3}$, and batch size $128$. For ViT-B/16, Exact+O instead uses the AdamW training protocol with early stopping described above. At the attacked layer $\ell^*$, the trusted service internally evaluates the aggregate forget-set gradient at the two fixed checkpoints and releases only their precomputed difference. It releases neither constituent gradient nor any per-sample gradient.}

\rv{The deletion sizes are $n\in\{1,8,16,32\}$ where used by the corresponding experiment. The $n=1$ setting provides a no-separation reference, whereas $n=8$--$32$ measures the effect of batch aggregation targeted by S-SURE. We stop at $n=32$ because PSNR decreases from $n=8$ to $n=32$ in all 18 baseline-comparison settings, while residual unlearning noise further limits separation at larger batch sizes.}

\paragraph{HRec adaptation.}
HRec was originally evaluated on comparatively simple predictive models. For the cross-setting reference in the main paper, we extend its reconstruction procedure to FC, ConvNet, and ResNet18 and restrict it to the same architecture-specific attacked layer. \rv{Accordingly,} in each leakage regime, adapted HRec receives the same attacked-layer signal used by S-SURE: the attacked-layer checkpoint delta under approximate unlearning and the precomputed aggregate gradient difference under Exact+O. No Fisher estimate or auxiliary retain samples are used. Dummy inputs are optimized against this signal using normalized $\ell_2$ gradient matching plus a $0.1$-weighted cosine loss and total variation. FC uses $5{,}000$ Adam iterations, learning rate $0.1$, and TV weight $10^{-4}$. ConvNet uses $10{,}000$ iterations, learning rate $0.01$, and TV weight $10^{-3}$. ResNet18 uses $12{,}000$ iterations with the ConvNet learning rate and TV weight. \rv{All methods compared within a setting use the same forget/retain split and deletion batches.}

\subsection{\rv{Feature-inversion objective}}
\rv{After signal separation, the treatment of the source estimate $\hat{X}$ depends on the attacked layer. Input-space rows require no further inversion, whereas hidden embeddings must be mapped back to images.} Feature inversion uses the regime-specific reference model
\begin{align}
\vartheta_r =
\begin{cases}
\theta, & \text{approximate},\\
\theta_u, & \text{exact oracle}.
\end{cases}
\end{align}
When the selected layer receives nonnegative post-activation features, we resolve the ICA sign ambiguity before feature inversion by defining $\hat{X}^{+}=|\hat{X}|$ elementwise. Positive scale ambiguity is immaterial to the cosine-similarity term. The permutation remains arbitrary because S-SURE reconstructs an unordered set.

We employ a Feature Inversion Attack (FIA) \cite{Mahendran_2015_CVPR}. Let $X^*=\{x_1^*,\ldots,x_n^*\}$ denote the dummy input batch and let $Y^*$ denote learnable dummy labels. We jointly optimize $X^*$ and $Y^*$ using the recovered features $\hat{X}^{+}$ and the regime-specific observed signal $\nabla^*_{\ell^*}$ by minimizing
\begin{align}
\mathcal{L}_{\mathrm{rec}}
&=\frac{\lambda_{\mathrm{FI}}}{n}\sum_{j=1}^{n}
\left[1-\operatorname{CS}\!\left(
\operatorname{Enc}_{\vartheta_r}(x_j^*),\hat{x}^{+}_j
\right)\right] \nonumber\\
&\quad+\lambda_{\mathrm{GM}}
\mathcal{D}_{\mathrm{grad}}\!\left(\right. \nonumber\\
&\qquad\left.g_{\ell^*}(\vartheta_r;X^*,Y^*),
\nabla^*_{\ell^*}\right)
+\lambda_{\mathrm{TV}}\operatorname{TV}(X^*).
\end{align}
Here, $\operatorname{Enc}_{\vartheta_r}(\cdot)$ denotes the layers preceding the target fully connected layer. The operator $\operatorname{CS}$ is cosine similarity, \rv{$\mathcal{D}_{\mathrm{grad}}$ is an auxiliary feature-inversion heuristic that measures the cosine distance between the dummy batch gradient and the regime-specific attacked-layer signal}, and $\operatorname{TV}$ denotes total variation. Optimization begins from randomly initialized dummy inputs, which are projected onto the valid normalized pixel range after each step. The labels are optimized jointly with the inputs, and the attacker receives no forgotten labels.

\subsection{Attack optimization}
\rv{The following canonical presets instantiate the objectives above in the main reconstruction experiments.} For FC, Approx. uses ICA learning rate $0.001$, $\lambda_{\rm decor}=3$, $\tau=5.5$, and $40{,}000$ ICA iterations. Exact+O uses learning rate $0.01$ with the same remaining settings. FC separation directly returns image-space sources and therefore requires no feature-inversion stage. For ConvNet, Approx. uses ICA learning rate $0.01$, $\lambda_{\rm decor}=3$, $\tau=5.5$, $20{,}000$ ICA iterations, and $25{,}000$ feature-inversion iterations. Exact+O uses $\lambda_{\rm decor}=5$, $\tau=7.5$, $40{,}000$ ICA iterations, and $50{,}000$ feature-inversion iterations. ResNet18 uses ICA learning rate $0.01$, $\lambda_{\rm decor}=5$, and $\tau=7.5$ in both regimes, with $20{,}000$ ICA and $25{,}000$ feature-inversion iterations.

ICA initializes $W_{\mathrm{ICA}}$ to the identity, uses Adam, clips its gradient norm to $1.0$, and projects every row to unit norm after each update. Whitening retains $n$ components, adds $10^{-6}I$ to the covariance matrix, and uses an eigenvalue square-root epsilon of $10^{-8}$. Common weights are $\lambda_F=0.01$ and unit weight on the log-cosh contrast. Input-space FC experiments use $\lambda_{P,\mathrm{ICA}}=0.1$ through \texttt{--tv=0.1}. Feature-space experiments set this ICA prior to zero. Feature inversion uses Adam with learning rate $0.1$, cosine scheduling, $\lambda_{\mathrm{FI}}=0.8$, $\lambda_{\mathrm{GM}}=1$, and $\lambda_{\mathrm{TV}}=0.1$. Its gradient-matching term compares the dummy attacked-layer gradient with the regime-specific attacked-layer signal. Dummy inputs are projected to the valid normalized pixel range after every update, and dummy labels are jointly optimized.

\rv{By contrast, the deletion-count misspecification diagnostic uses $1{,}000$ ICA iterations. This reduced budget is used only for the diagnostic and not for the main reconstruction table.}

\subsection{\rv{Deletion-request protocols}}
\rv{The non-IID and class-imbalanced experiments preserve the batch size used in the main evaluation while changing the composition of the deletion stream. For the class-imbalanced setting, the $10{:}1$ ratio is defined over the complete 80-sample stream. The class-level proxy uses one fixed class across ten batches of eight samples because deleting the entire class in one batch would violate $m\geq n$.}

\subsection{\rv{Rank-based deletion-count estimation}}\label{sec:supp-count-estimation}
\rv{When $n$ is unavailable from request metadata or audit logs, we diagnostically apply SVD to the centered observation $G_c$, count the components $r_{\mathrm{MP}}$ above a Marchenko--Pastur noise threshold \cite{marvcenko1967distribution}, and use the regime-specific proxy $\hat n=\lceil r_{\mathrm{MP}}/2\rceil$. Structured residuals can add or suppress spectral directions and bias the estimate, so the main experiments retain the metadata assumption.}

\subsection{\rv{Runtime comparison}}
\rv{Beyond attack quality, Table~\ref{tab:runtime-comparison} compares the wall-clock cost of unlearning and subsequent S-SURE recovery for the same CIFAR10 deletion batch with $n=32$ on an NVIDIA GeForce RTX 4080 SUPER. Approx. reports GDA unlearning followed by recovery from the checkpoint update, whereas Exact+O reports retained-data retraining followed by recovery from the aggregate-gradient oracle.}

\begin{table}[!htbp]
\centering
\caption{\rv{Wall-clock time in seconds, reported as mean $\pm$ standard deviation over five runs.}}
\label{tab:runtime-comparison}
\small
\setlength{\tabcolsep}{3pt}
\begin{tabular}{@{}llrr@{}}
\toprule
\rv{Model} & \rv{Operation} & \rv{Approx.} & \rv{Exact+O} \\
\midrule
\multirow{2}{*}{\rv{FC}}
 & \rv{Base operation} & \rv{$0.029\pm0.015$} & \rv{$225.61\pm2.00$} \\
 & \rv{S-SURE recovery} & \rv{$33.29\pm0.25$} & \rv{$33.43\pm0.62$} \\
\multirow{2}{*}{\rv{ConvNet}}
 & \rv{Base operation} & \rv{$0.030\pm0.003$} & \rv{$230.31\pm2.73$} \\
 & \rv{S-SURE recovery} & \rv{$69.06\pm0.36$} & \rv{$138.17\pm0.98$} \\
\multirow{2}{*}{\rv{ResNet18}}
 & \rv{Base operation} & \rv{$0.237\pm0.004$} & \rv{$380.46\pm0.72$} \\
 & \rv{S-SURE recovery} & \rv{$234.14\pm0.38$} & \rv{$233.95\pm0.12$} \\
\bottomrule
\end{tabular}
\end{table}

\subsection{\rv{Evaluation and matching protocol}}
\rv{Finally, we distinguish attack-side processing from evaluator-only alignment.} ICA returns an unordered set and is ambiguous up to sign and scale. For feature-space evaluation, recovered and true centered components are matched one-to-one by the Hungarian algorithm using absolute cosine similarity. After matching, a least-squares scalar and offset are fitted only for NMSE and $R^2$ evaluation. \rv{For direct FC image-space separation, recovered sources are min--max scaled to $[0,1]$ without ground truth, which is used only to select ICA polarity and perform Hungarian matching at evaluation under the same protocol for all baselines.}

For feature inversion, carrying an evaluator permutation into the dummy-input indices only relabels an unordered optimization problem: the feature loss is summed over components, and the gradient-matching term is invariant to a common permutation of the dummy batch. It therefore does not associate an output with a deletion record or improve the unordered reconstruction objective. MSE, PSNR, and LPIPS are computed after this evaluation alignment. Reported means and standard deviations aggregate sample-level metrics over the ten deletion batches in each setting.

\section{Additional experimental results}
\rv{This section expands the aggregate results in the main paper. We first report per-dataset reconstruction metrics, then examine regularization and robustness, and finally provide complete leakage metrics and qualitative examples.}

\subsection{Detailed reconstruction metrics}
\rv{Tables~\ref{tab:detailed-mse} and~\ref{tab:detailed-lpips} expand the aggregate S-SURE reconstruction results into per-dataset MSE and LPIPS statistics for each architecture, regime, and deletion-batch size. Tables~\ref{tab:detailed-hu-lpips} and~\ref{tab:detailed-hrec-lpips} report the corresponding per-dataset LPIPS values for Hu-UIA and HRec. C10 and C100 denote CIFAR10 and CIFAR100, respectively.}

\rv{Table~\ref{tab:detailed-mse} shows that FC and ConvNet have MSE below $0.1$ in every listed setting. Under approximate unlearning at $n=8$, STL10--FC reaches $0.014\pm0.012$ MSE. Table~\ref{tab:detailed-lpips} further shows that CIFAR10--FC reaches $0.026\pm0.024$ LPIPS in the same regime and batch size. ResNet18 has higher MSE in several settings, including values near $0.12$ at $n=32$.}

\rv{Taken together with the main-paper PSNR results, the LPIPS values in Table~\ref{tab:detailed-lpips} show that the two metrics do not rank the leakage regimes consistently for ResNet18. For example, approximate unlearning has higher PSNR than Exact+O on CIFAR10 at batch size $8$ ($10.79$ versus $9.91$ dB) but also higher LPIPS ($0.574$ versus $0.202$). We therefore report both pixel-level and perceptual metrics rather than treating either regime as uniformly easier.}

\begin{center}
\centering
\small
\setlength{\tabcolsep}{1pt}
\begin{tabular}{@{}llrccc@{}}
\toprule
Data & Regime & $n$ & FC & ConvNet & ResNet18 \\
\midrule
\multirow{6}{*}{C10} & \multirow{3}{*}{Exact+O} & 8  & $0.025\pm0.021$ & $0.046\pm0.018$ & $0.110\pm0.046$ \\
 & & 16 & $0.028\pm0.017$ & $0.079\pm0.048$ & $0.112\pm0.039$ \\
 & & 32 & $0.044\pm0.025$ & $0.091\pm0.033$ & $0.127\pm0.050$ \\
 & \multirow{3}{*}{Approx.} & 8  & $0.024\pm0.032$ & $0.062\pm0.031$ & $0.091\pm0.036$ \\
 & & 16 & $0.028\pm0.027$ & $0.081\pm0.029$ & $0.086\pm0.038$ \\
 & & 32 & $0.040\pm0.020$ & $0.085\pm0.031$ & $0.125\pm0.044$ \\
\midrule
\multirow{6}{*}{STL10} & \multirow{3}{*}{Exact+O} & 8  & $0.022\pm0.034$ & $0.074\pm0.031$ & $0.099\pm0.038$ \\
 & & 16 & $0.023\pm0.022$ & $0.079\pm0.031$ & $0.099\pm0.032$ \\
 & & 32 & $0.024\pm0.015$ & $0.078\pm0.028$ & $0.111\pm0.037$ \\
 & \multirow{3}{*}{Approx.} & 8  & $0.014\pm0.012$ & $0.056\pm0.018$ & $0.075\pm0.033$ \\
 & & 16 & $0.019\pm0.015$ & $0.061\pm0.026$ & $0.087\pm0.021$ \\
 & & 32 & $0.024\pm0.013$ & $0.074\pm0.024$ & $0.099\pm0.039$ \\
\midrule
\multirow{6}{*}{C100} & \multirow{3}{*}{Exact+O} & 8  & $0.067\pm0.043$ & $0.078\pm0.049$ & $0.100\pm0.049$ \\
 & & 16 & $0.087\pm0.041$ & $0.089\pm0.032$ & $0.116\pm0.042$ \\
 & & 32 & $0.091\pm0.035$ & $0.093\pm0.031$ & $0.129\pm0.080$ \\
 & \multirow{3}{*}{Approx.} & 8  & $0.042\pm0.021$ & $0.079\pm0.048$ & $0.099\pm0.054$ \\
 & & 16 & $0.064\pm0.044$ & $0.094\pm0.051$ & $0.102\pm0.049$ \\
 & & 32 & $0.068\pm0.038$ & $0.097\pm0.048$ & $0.108\pm0.043$ \\
\bottomrule
\end{tabular}
\captionof{table}{\rv{S-SURE MSE, reported as mean $\pm$ standard deviation over ten deletion batches.}}
\label{tab:detailed-mse}
\end{center}

\begin{center}
\centering
\small
\setlength{\tabcolsep}{1pt}
\begin{tabular}{@{}llrccc@{}}
\toprule
Data & Regime & $n$ & FC & ConvNet & ResNet18 \\
\midrule
\multirow{6}{*}{C10} & \multirow{3}{*}{Exact+O} & 8  & $0.033\pm0.029$ & $0.072\pm0.054$ & $0.202\pm0.071$ \\
 & & 16 & $0.041\pm0.025$ & $0.204\pm0.106$ & $0.267\pm0.066$ \\
 & & 32 & $0.077\pm0.052$ & $0.215\pm0.058$ & $0.216\pm0.055$ \\
 & \multirow{3}{*}{Approx.} & 8  & $0.026\pm0.024$ & $0.073\pm0.036$ & $0.574\pm0.103$ \\
 & & 16 & $0.035\pm0.028$ & $0.193\pm0.077$ & $0.514\pm0.089$ \\
 & & 32 & $0.065\pm0.027$ & $0.201\pm0.047$ & $0.231\pm0.072$ \\
\midrule
\multirow{6}{*}{STL10} & \multirow{3}{*}{Exact+O} & 8  & $0.146\pm0.230$ & $0.597\pm0.087$ & $0.606\pm0.061$ \\
 & & 16 & $0.111\pm0.068$ & $0.642\pm0.111$ & $0.581\pm0.072$ \\
 & & 32 & $0.124\pm0.062$ & $0.677\pm0.080$ & $0.577\pm0.060$ \\
 & \multirow{3}{*}{Approx.} & 8  & $0.100\pm0.080$ & $0.596\pm0.192$ & $0.538\pm0.080$ \\
 & & 16 & $0.093\pm0.064$ & $0.521\pm0.087$ & $0.580\pm0.063$ \\
 & & 32 & $0.121\pm0.050$ & $0.690\pm0.075$ & $0.582\pm0.062$ \\
\midrule
\multirow{6}{*}{C100} & \multirow{3}{*}{Exact+O} & 8  & $0.125\pm0.080$ & $0.280\pm0.051$ & $0.225\pm0.078$ \\
 & & 16 & $0.159\pm0.064$ & $0.180\pm0.062$ & $0.285\pm0.068$ \\
 & & 32 & $0.149\pm0.064$ & $0.201\pm0.057$ & $0.257\pm0.115$ \\
 & \multirow{3}{*}{Approx.} & 8  & $0.078\pm0.051$ & $0.197\pm0.082$ & $0.633\pm0.042$ \\
 & & 16 & $0.131\pm0.116$ & $0.231\pm0.096$ & $0.620\pm0.053$ \\
 & & 32 & $0.116\pm0.081$ & $0.246\pm0.108$ & $0.381\pm0.077$ \\
\bottomrule
\end{tabular}
\captionof{table}{\rv{S-SURE LPIPS, reported as mean $\pm$ standard deviation over ten deletion batches.}}
\label{tab:detailed-lpips}
\end{center}

\begin{center}
\centering
\small
\setlength{\tabcolsep}{1.2pt}
\begin{tabular}{@{}llrccc@{}}
\toprule
\rv{Data} & \rv{Regime} & \rv{$n$} & \rv{FC} & \rv{ConvNet} & \rv{ResNet18} \\
\midrule
\multirow{6}{*}{\rv{C10}} & \multirow{3}{*}{\rv{Exact+O}} & \rv{8}  & \rv{$0.328\pm0.060$} & \rv{$0.225\pm0.172$} & \rv{$0.181\pm0.039$} \\
 & & \rv{16} & \rv{$0.455\pm0.070$} & \rv{$0.388\pm0.088$} & \rv{$0.179\pm0.040$} \\
 & & \rv{32} & \rv{$0.411\pm0.052$} & \rv{$0.354\pm0.111$} & \rv{$0.149\pm0.113$} \\
 & \multirow{3}{*}{\rv{Approx.}} & \rv{8}  & \rv{$0.239\pm0.062$} & \rv{$0.262\pm0.116$} & \rv{$0.313\pm0.099$} \\
 & & \rv{16} & \rv{$0.232\pm0.075$} & \rv{$0.459\pm0.067$} & \rv{$0.225\pm0.057$} \\
 & & \rv{32} & \rv{$0.321\pm0.090$} & \rv{$0.210\pm0.070$} & \rv{$0.230\pm0.067$} \\
\midrule
\multirow{6}{*}{\rv{STL10}} & \multirow{3}{*}{\rv{Exact+O}} & \rv{8}  & \rv{$0.893\pm0.071$} & \rv{$0.799\pm0.116$} & \rv{$0.889\pm0.114$} \\
 & & \rv{16} & \rv{$0.776\pm0.109$} & \rv{$1.179\pm0.109$} & \rv{$0.868\pm0.090$} \\
 & & \rv{32} & \rv{$1.288\pm0.071$} & \rv{$1.173\pm0.119$} & \rv{$0.938\pm0.070$} \\
 & \multirow{3}{*}{\rv{Approx.}} & \rv{8}  & \rv{$0.862\pm0.123$} & \rv{$0.891\pm0.071$} & \rv{$0.658\pm0.055$} \\
 & & \rv{16} & \rv{$0.713\pm0.110$} & \rv{$0.689\pm0.066$} & \rv{$0.696\pm0.064$} \\
 & & \rv{32} & \rv{$0.891\pm0.162$} & \rv{$1.288\pm0.074$} & \rv{$0.607\pm0.069$} \\
\midrule
\multirow{6}{*}{\rv{C100}} & \multirow{3}{*}{\rv{Exact+O}} & \rv{8}  & \rv{$0.457\pm0.133$} & \rv{$0.205\pm0.049$} & \rv{$0.227\pm0.085$} \\
 & & \rv{16} & \rv{$0.301\pm0.095$} & \rv{$0.224\pm0.079$} & \rv{$0.207\pm0.067$} \\
 & & \rv{32} & \rv{$0.281\pm0.080$} & \rv{$0.200\pm0.077$} & \rv{$0.197\pm0.069$} \\
 & \multirow{3}{*}{\rv{Approx.}} & \rv{8}  & \rv{$0.299\pm0.106$} & \rv{$0.251\pm0.082$} & \rv{$0.228\pm0.098$} \\
 & & \rv{16} & \rv{$0.333\pm0.116$} & \rv{$0.223\pm0.090$} & \rv{$0.185\pm0.049$} \\
 & & \rv{32} & \rv{$0.356\pm0.128$} & \rv{$0.241\pm0.085$} & \rv{$0.242\pm0.053$} \\
\bottomrule
\end{tabular}
\captionof{table}{\rv{Per-dataset Hu-UIA LPIPS, reported as mean $\pm$ standard deviation over ten deletion batches.}}
\label{tab:detailed-hu-lpips}
\end{center}

\begin{center}
\centering
\small
\setlength{\tabcolsep}{1.2pt}
\begin{tabular}{@{}llrccc@{}}
\toprule
\rv{Data} & \rv{Regime} & \rv{$n$} & \rv{FC} & \rv{ConvNet} & \rv{ResNet18} \\
\midrule
\multirow{6}{*}{\rv{C10}} & \multirow{3}{*}{\rv{Exact+O}} & \rv{8}  & \rv{$0.308\pm0.066$} & \rv{$0.317\pm0.076$} & \rv{$0.329\pm0.071$} \\
 & & \rv{16} & \rv{$0.196\pm0.057$} & \rv{$0.250\pm0.079$} & \rv{$0.359\pm0.071$} \\
 & & \rv{32} & \rv{$0.201\pm0.053$} & \rv{$0.249\pm0.061$} & \rv{$0.331\pm0.062$} \\
 & \multirow{3}{*}{\rv{Approx.}} & \rv{8}  & \rv{$0.296\pm0.099$} & \rv{$0.278\pm0.100$} & \rv{$0.311\pm0.049$} \\
 & & \rv{16} & \rv{$0.227\pm0.031$} & \rv{$0.267\pm0.071$} & \rv{$0.339\pm0.058$} \\
 & & \rv{32} & \rv{$0.178\pm0.064$} & \rv{$0.301\pm0.082$} & \rv{$0.342\pm0.057$} \\
\midrule
\multirow{6}{*}{\rv{STL10}} & \multirow{3}{*}{\rv{Exact+O}} & \rv{8}  & \rv{$0.726\pm0.068$} & \rv{$0.698\pm0.074$} & \rv{$0.869\pm0.151$} \\
 & & \rv{16} & \rv{$0.636\pm0.063$} & \rv{$0.645\pm0.102$} & \rv{$0.796\pm0.088$} \\
 & & \rv{32} & \rv{$0.698\pm0.070$} & \rv{$0.733\pm0.117$} & \rv{$0.890\pm0.076$} \\
 & \multirow{3}{*}{\rv{Approx.}} & \rv{8}  & \rv{$0.600\pm0.140$} & \rv{$0.822\pm0.072$} & \rv{$0.688\pm0.057$} \\
 & & \rv{16} & \rv{$0.694\pm0.079$} & \rv{$0.712\pm0.073$} & \rv{$0.734\pm0.100$} \\
 & & \rv{32} & \rv{$0.675\pm0.069$} & \rv{$0.607\pm0.073$} & \rv{$0.816\pm0.111$} \\
\midrule
\multirow{6}{*}{\rv{C100}} & \multirow{3}{*}{\rv{Exact+O}} & \rv{8}  & \rv{$0.254\pm0.063$} & \rv{$0.256\pm0.108$} & \rv{$0.258\pm0.072$} \\
 & & \rv{16} & \rv{$0.255\pm0.066$} & \rv{$0.244\pm0.078$} & \rv{$0.290\pm0.105$} \\
 & & \rv{32} & \rv{$0.264\pm0.068$} & \rv{$0.269\pm0.077$} & \rv{$0.286\pm0.098$} \\
 & \multirow{3}{*}{\rv{Approx.}} & \rv{8}  & \rv{$0.244\pm0.068$} & \rv{$0.258\pm0.039$} & \rv{$0.305\pm0.069$} \\
 & & \rv{16} & \rv{$0.220\pm0.067$} & \rv{$0.300\pm0.087$} & \rv{$0.118\pm0.035$} \\
 & & \rv{32} & \rv{$0.242\pm0.068$} & \rv{$0.278\pm0.108$} & \rv{$0.326\pm0.096$} \\
\bottomrule
\end{tabular}
\captionof{table}{\rv{Per-dataset HRec LPIPS, reported as mean $\pm$ standard deviation over ten deletion batches.}}
\label{tab:detailed-hrec-lpips}
\end{center}

\subsection{\rv{Frobenius regularization statistics}}\label{sec:supp-frobenius-statistics}
\rv{We next examine whether the gains over the unregularized variant persist across datasets and deletion-batch sizes. Tables~\ref{tab:frobenius-convnet} and~\ref{tab:frobenius-resnet} provide the per-setting statistics behind the regularization results summarized in the main paper. Values are mean $\pm$ standard deviation over ten deletion batches, and adjusted $p$-values use two-sided Welch tests with Holm--Bonferroni correction.}
\begin{center}
\centering
\small
\setlength{\tabcolsep}{2pt}
\begin{tabular}{@{}lrccc@{}}
\toprule
\rv{Data} & \rv{$n$} & \rv{Frob.} & \rv{w/o Frob.} & \rv{$p_{\mathrm{adj}}$} \\
\midrule
\rv{C10}  & \rv{8}  & \rv{$13.08\pm0.204$} & \rv{$11.86\pm0.187$} & \rv{$<0.001$} \\
 & \rv{16} & \rv{$11.23\pm0.402$} & \rv{$10.75\pm0.173$} & \rv{$0.009$} \\
 & \rv{32} & \rv{$10.99\pm0.395$} & \rv{$10.93\pm0.418$} & \rv{$0.745$} \\
\rv{C100} & \rv{8}  & \rv{$11.61\pm0.347$} & \rv{$10.50\pm0.286$} & \rv{$<0.001$} \\
 & \rv{16} & \rv{$10.88\pm0.271$} & \rv{$10.35\pm0.318$} & \rv{$0.003$} \\
 & \rv{32} & \rv{$10.71\pm0.763$} & \rv{$8.59\pm0.912$} & \rv{$<0.001$} \\
\rv{STL10} & \rv{8}  & \rv{$14.69\pm0.930$} & \rv{$12.04\pm1.072$} & \rv{$<0.001$} \\
 & \rv{16} & \rv{$12.42\pm0.587$} & \rv{$11.29\pm0.642$} & \rv{$0.003$} \\
 & \rv{32} & \rv{$11.51\pm0.173$} & \rv{$11.19\pm0.141$} & \rv{$0.001$} \\
\bottomrule
\end{tabular}
\captionof{table}{\rv{ConvNet PSNR (dB) with and without Frobenius regularization under Approx.}}
\label{tab:frobenius-convnet}
\end{center}

\begin{center}
\centering
\small
\setlength{\tabcolsep}{2pt}
\begin{tabular}{@{}lrccc@{}}
\toprule
\rv{Data} & \rv{$n$} & \rv{Frob.} & \rv{w/o Frob.} & \rv{$p_{\mathrm{adj}}$} \\
\midrule
\rv{C10}  & \rv{8}  & \rv{$10.79\pm0.187$} & \rv{$9.86\pm0.162$} & \rv{$<0.001$} \\
 & \rv{16} & \rv{$10.65\pm0.214$} & \rv{$9.01\pm0.241$} & \rv{$<0.001$} \\
 & \rv{32} & \rv{$9.33\pm0.263$} & \rv{$8.67\pm0.228$} & \rv{$<0.001$} \\
\rv{C100} & \rv{8}  & \rv{$10.55\pm0.083$} & \rv{$10.38\pm0.096$} & \rv{$0.001$} \\
 & \rv{16} & \rv{$10.43\pm0.112$} & \rv{$10.19\pm0.127$} & \rv{$0.001$} \\
 & \rv{32} & \rv{$10.00\pm0.058$} & \rv{$9.89\pm0.071$} & \rv{$0.001$} \\
\rv{STL10} & \rv{8}  & \rv{$11.70\pm0.214$} & \rv{$11.13\pm0.263$} & \rv{$<0.001$} \\
 & \rv{16} & \rv{$10.72\pm0.148$} & \rv{$10.34\pm0.173$} & \rv{$<0.001$} \\
 & \rv{32} & \rv{$10.37\pm0.041$} & \rv{$10.28\pm0.052$} & \rv{$0.001$} \\
\bottomrule
\end{tabular}
\captionof{table}{\rv{ResNet18 PSNR (dB) with and without Frobenius regularization under Approx.}}
\label{tab:frobenius-resnet}
\end{center}

\rv{For ConvNet, Frobenius improves PSNR by $0.06$--$2.65$ dB across ten Approx. deletion batches, with eight of nine differences being significant. For ResNet18, the improvement is $0.09$--$1.64$ dB. All nine ResNet18 differences remain significant after Holm--Bonferroni correction, although five gains are below $0.4$ dB. For reference, the CIFAR10--FC comparison summarized in the main paper gives a $6.72$ dB gain at $n=8$. Together, these results indicate that Frobenius generally improves recovery, although its benefit is smaller for deeper models.}

\subsection{\rv{Robustness to non-forget signal}}
\rv{We then evaluate robustness when the observed update contains non-forget signal. We scale the empirical residual $N$ from $+20$ to $-10$ dB, where $0$ dB gives the non-forget and estimated forget components equal Frobenius norms. Native denotes the unscaled empirical residual. Table~\ref{tab:nonforget-signal} reports Hungarian-matched absolute source cosine before feature inversion.}

\begin{table}[!htbp]
\centering
\small
\setlength{\tabcolsep}{3pt}
\begin{tabular}{@{}lccc@{}}
\toprule
\rv{Signal level} & \rv{FC} & \rv{ConvNet} & \rv{ResNet18} \\
\midrule
\rv{Clean}    & \rv{$0.529\pm0.025$} & \rv{$0.548\pm0.033$} & \rv{$0.560\pm0.009$} \\
\rv{$+20$ dB} & \rv{$0.515\pm0.024$} & \rv{$0.494\pm0.031$} & \rv{$0.524\pm0.014$} \\
\rv{$+10$ dB} & \rv{$0.445\pm0.027$} & \rv{$0.415\pm0.023$} & \rv{$0.438\pm0.013$} \\
\rv{Native}   & \rv{$0.429\pm0.038$} & \rv{$0.374\pm0.025$} & \rv{$0.394\pm0.016$} \\
\rv{$+5$ dB}  & \rv{$0.416\pm0.032$} & \rv{$0.367\pm0.026$} & \rv{$0.387\pm0.017$} \\
\rv{$0$ dB}   & \rv{$0.379\pm0.020$} & \rv{$0.326\pm0.021$} & \rv{$0.326\pm0.027$} \\
\rv{$-5$ dB}  & \rv{$0.318\pm0.022$} & \rv{$0.284\pm0.017$} & \rv{$0.255\pm0.029$} \\
\rv{$-10$ dB} & \rv{$0.249\pm0.024$} & \rv{$0.227\pm0.019$} & \rv{$0.178\pm0.027$} \\
\bottomrule
\end{tabular}
\caption{\rv{Matched source cosine for $n=16$ on CIFAR10 under non-forget contamination, reported as mean $\pm$ standard deviation over ten deletion batches.}}
\label{tab:nonforget-signal}
\end{table}

\rv{Table~\ref{tab:nonforget-signal} shows that cosine decreases by approximately $28\%$, $41\%$, and $42\%$ from the clean FC, ConvNet, and ResNet18 values at $0$ dB, respectively. All three architectures remain above half of their clean cosine at $0$ dB. ResNet18 falls below this level between $0$ and $-5$ dB, while FC and ConvNet fall below it between $-5$ and $-10$ dB. These results indicate that non-forget contamination reduces source recovery before feature inversion, with ResNet18 reaching the half-cosine threshold earlier than FC and ConvNet.}

\subsection{Feature and semantic leakage metrics}
\rv{We next expand the compact feature and semantic leakage results from the main paper. All approximate-regime results use the same 20-step GDA procedure described in Section~\ref{sec:supp-models-data-unlearning}. Tables~\ref{tab:supp-feature-recovery-full} and~\ref{tab:supp-semantic-leakage-full} report the complete ConvNet feature-recovery, classification, and record-linkage metrics.}

\begin{table}[!htbp]
\centering
\small
\setlength{\tabcolsep}{3pt}
\begin{tabular}{@{}llcc@{}}
\toprule
\textbf{Data/$n$} & \textbf{Metric} & \textbf{Approx.} & \textbf{Exact+O} \\
\midrule
\multirow{3}{*}{C10/8} & Cos. & $0.457\pm0.246$ & $0.455\pm0.373$ \\
 & NMSE & $0.671\pm0.212$ & $0.562\pm0.303$ \\
 & $R^2$ & $0.269\pm0.232$ & $0.344\pm0.350$ \\
\multirow{3}{*}{C10/32} & Cos. & $0.306\pm0.136$ & $0.310\pm0.175$ \\
 & NMSE & $0.814\pm0.096$ & $0.749\pm0.105$ \\
 & $R^2$ & $0.112\pm0.103$ & $0.127\pm0.119$ \\
\multirow{3}{*}{C100/8} & Cos. & $0.469\pm0.185$ & $0.440\pm0.255$ \\
 & NMSE & $0.682\pm0.160$ & $0.643\pm0.212$ \\
 & $R^2$ & $0.253\pm0.174$ & $0.257\pm0.245$ \\
\multirow{3}{*}{C100/32} & Cos. & $0.295\pm0.125$ & $0.290\pm0.132$ \\
 & NMSE & $0.817\pm0.092$ & $0.783\pm0.082$ \\
 & $R^2$ & $0.103\pm0.100$ & $0.101\pm0.089$ \\
\multirow{3}{*}{STL10/8} & Cos. & $0.499\pm0.262$ & $0.499\pm0.375$ \\
 & NMSE & $0.572\pm0.207$ & $0.500\pm0.292$ \\
 & $R^2$ & $0.316\pm0.245$ & $0.387\pm0.357$ \\
\multirow{3}{*}{STL10/32} & Cos. & $0.320\pm0.145$ & $0.333\pm0.198$ \\
 & NMSE & $0.734\pm0.097$ & $0.685\pm0.121$ \\
 & $R^2$ & $0.123\pm0.107$ & $0.150\pm0.139$ \\
\bottomrule
\end{tabular}
\caption{\rv{Complete ConvNet feature-recovery metrics over ten deletion batches.}}
\label{tab:supp-feature-recovery-full}
\end{table}

\begin{table}[!htbp]
\centering
\small
\setlength{\tabcolsep}{2pt}
\begin{tabular}{@{}lcccc@{}}
\toprule
\textbf{Data/$n$} & \textbf{T1 A/E} & \textbf{T5 A/E} & \textbf{R@1 A/E} & \textbf{R@5 A/E} \\
\midrule
C10/8    & 17.50/17.50 & 62.50/73.75 & 45.00/51.25 & 61.25/61.25 \\
C10/32   & 12.50/10.63 & 53.13/54.06 & 25.00/36.88 & 40.94/51.56 \\
C100/8   & 2.50/1.25   & 8.75/6.25   & 55.00/50.00 & 75.00/70.00 \\
C100/32  & 0.94/1.56   & 7.50/6.25   & 14.69/28.75 & 28.13/46.88 \\
STL10/8  & 12.50/25.00 & 58.75/70.00 & 61.25/56.25 & 76.25/66.25 \\
STL10/32 & 14.06/10.94 & 55.94/63.75 & 41.88/38.13 & 55.63/56.56 \\
\bottomrule
\end{tabular}
\caption{\rv{Complete ConvNet classification and record-linkage metrics over ten deletion batches. C10 and C100 denote CIFAR10 and CIFAR100, respectively. A/E denotes Approx./Exact+O, and all values are percentages.}}
\label{tab:supp-semantic-leakage-full}
\end{table}

\rv{Together, Tables~\ref{tab:supp-feature-recovery-full} and~\ref{tab:supp-semantic-leakage-full} show that larger deletion batches reduce feature recovery and record linkage without eliminating either form of leakage across datasets or regimes.}

\subsection{Deletion-count misspecification}
\rv{Finally, Table~\ref{tab:count-misestimation} complements the rank-based estimate in Section~\ref{sec:supp-count-estimation} by controlling the count supplied to the attack. The table aggregates ten batches per setting with $1{,}000$ ICA iterations each, and cosine similarity is averaged over evaluation-matched components. Deletion-count misspecification produces a predictable trade-off rather than a binary failure. Underestimation caps coverage at $\hat n/n$ ($75\%$ or $87.5\%$), whereas overestimation preserves full coverage but lowers the maximum possible precision to $88.9\%$ or $80\%$ by introducing extra components. The slightly higher matched cosine under some incorrect counts results from having fewer or more candidates during evaluation-time Hungarian matching and should not be interpreted as improved attack quality. The exact count remains the cleanest and most interpretable setting.}

\begin{table}[!htbp]
\centering
\small
\setlength{\tabcolsep}{3pt}
\begin{tabular}{rrrrr}
\toprule
$n$ & $\hat n$ & Coverage & Precision UB & Cosine \\
\midrule
8  & 6  & 0.750 & 1.000 & 0.527 \\
8  & 7  & 0.875 & 1.000 & 0.509 \\
8  & 8  & 1.000 & 1.000 & 0.480 \\
8  & 9  & 1.000 & 0.889 & 0.508 \\
8  & 10 & 1.000 & 0.800 & 0.530 \\
32 & 24 & 0.750 & 1.000 & 0.351 \\
32 & 28 & 0.875 & 1.000 & 0.334 \\
32 & 32 & 1.000 & 1.000 & 0.317 \\
32 & 36 & 1.000 & 0.889 & 0.331 \\
32 & 40 & 1.000 & 0.800 & 0.343 \\
\bottomrule
\end{tabular}
\caption{\rv{Deletion-count misspecification over 400 ICA runs across CIFAR10, STL10, and both leakage regimes.}}
\label{tab:count-misestimation}
\end{table}

\subsection{Additional qualitative results}
\begin{figure}[!htbp]
    \centering
    \includegraphics[width=0.98\linewidth]{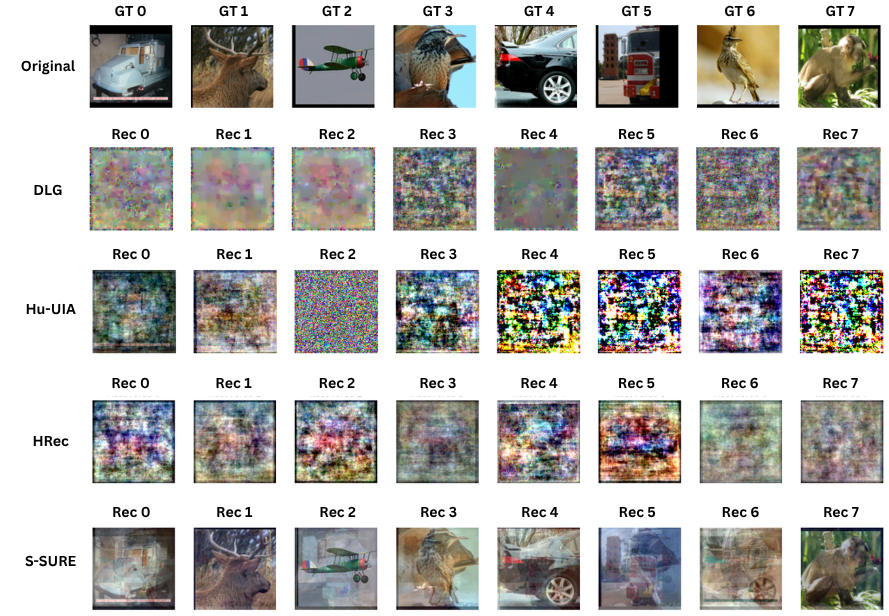}
    \caption{A subset of images reconstructed under Exact+O. \textit{GT} denotes ground truth and \textit{Rec} denotes reconstruction. The methods are adapted DLG, Hu-UIA, HRec, and full S-SURE, with batch size $8$ on STL10--FC.}
    \label{fig:compare-recovered-images-stl10-fc2-exact}
\end{figure}

\rv{We conclude with qualitative examples that complement the reconstruction metrics above. Figure~\ref{fig:compare-recovered-images-stl10-fc2-exact} compares methods under Exact+O, whose signal can contain representation drift between the original and retrained models. Adapted DLG and Hu-UIA are dominated by noise, while HRec retains limited structure in some cases. S-SURE yields more recognizable samples, consistent with the quantitative results.}

\begin{figure}[!htbp]
    \centering
    \subfloat[ConvNet\label{fig:stl10_conv2_batch16_exact}]{\includegraphics[width=0.98\linewidth]{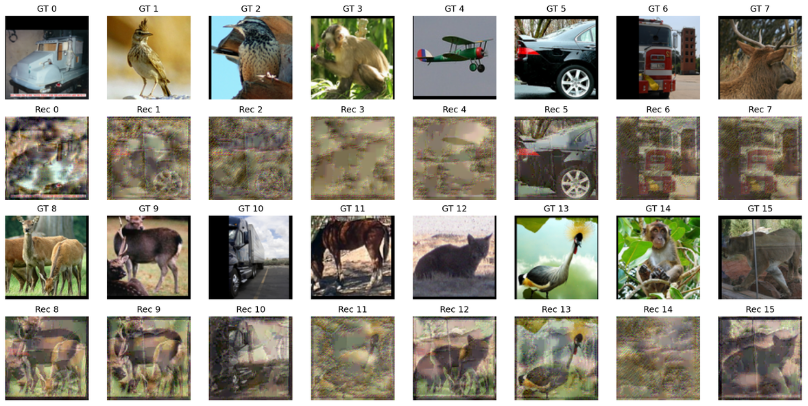}}
    \par\smallskip
    \subfloat[ResNet18\label{fig:stl10_resnet18_batch16_exact}]{\includegraphics[width=0.98\linewidth]{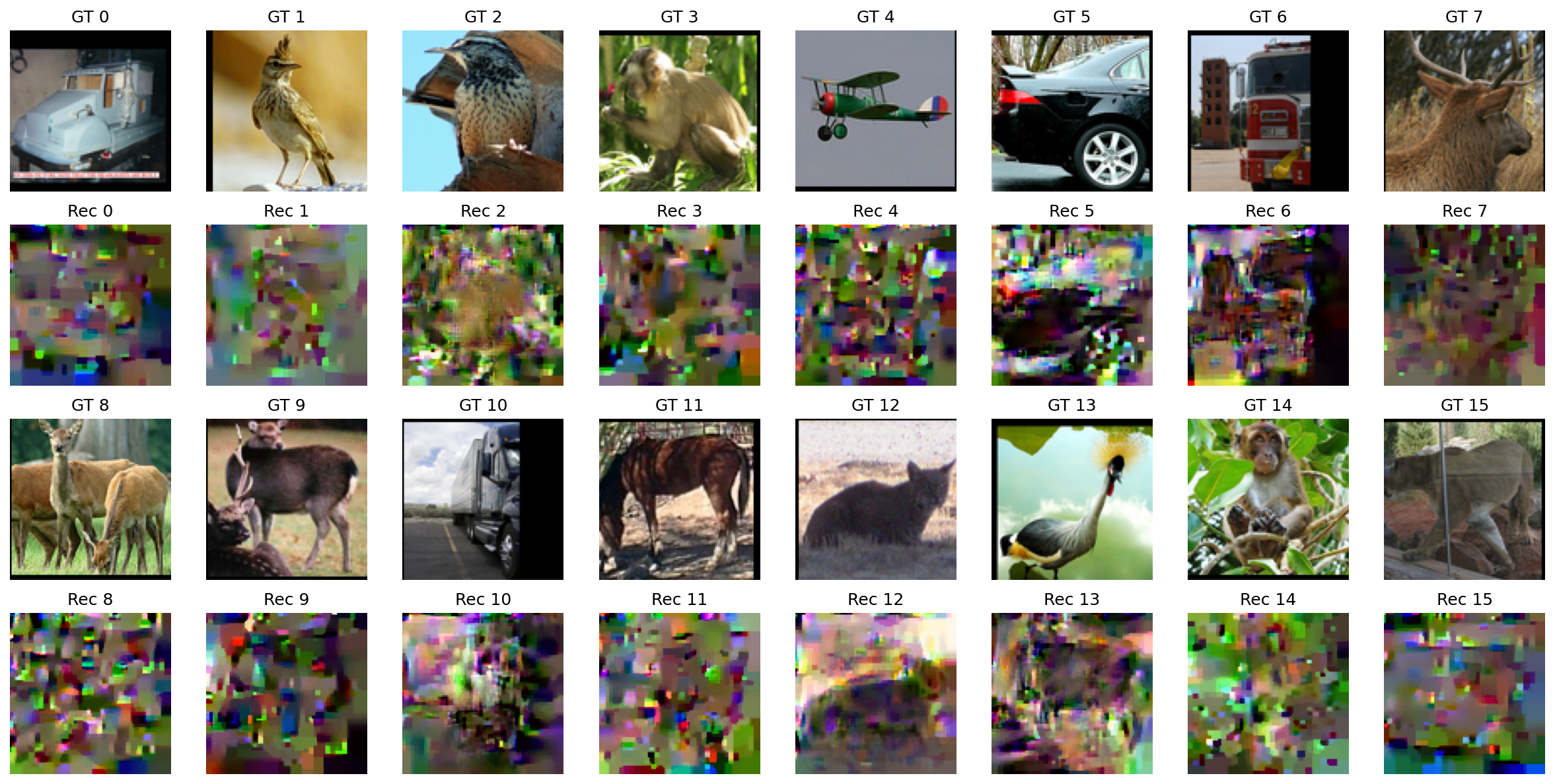}}
    \caption{Forgotten images reconstructed with a batch size of $16$ under Exact+O. The models used are ConvNet and ResNet18 on the STL10 dataset.}
    \label{fig:comparison_exact_unlearning_batch16}
\end{figure}

\rv{We next compare the deeper architectures under Exact+O in Figure~\ref{fig:comparison_exact_unlearning_batch16}. ConvNet retains recognizable structure in several samples, whereas the ResNet18 reconstructions are generally more distorted, consistent with Table~\ref{tab:detailed-mse}.}

\rv{Finally, Figures~\ref{fig:cifar100_fc2_batch32_approx} and~\ref{fig:cifar100_fc2_batch32_exact} show representative CIFAR100--FC reconstructions at batch size $32$. Several outputs retain visible color and shape structure in both regimes, while others contain substantial distortion.}

\begin{center}
    \centering
    \includegraphics[width=0.90\linewidth]{old-imgs/cifar100_fc2_approx_bs32_NE_OBJ.png}
    \captionof{figure}{\rv{Forgotten images reconstructed with a batch size of 32 under approximate unlearning using the FC model on CIFAR100.}}
    \label{fig:cifar100_fc2_batch32_approx}
\end{center}

\newpage

\begin{center}
    \centering
    \includegraphics[width=0.90\linewidth]{old-imgs/cifar100_fc2_exact_bs32_NE_OBJ.png}
    \captionof{figure}{\rv{Forgotten images reconstructed with a batch size of 32 under Exact+O using the FC model on CIFAR100.}}
    \label{fig:cifar100_fc2_batch32_exact}
\end{center}

\FloatBarrier


\SSUREAppendixFooter

\end{document}